\documentclass[a4paper,11pt,fleqn]{article}
\usepackage[utf8]{inputenc}
\usepackage[T1]{fontenc}    
\usepackage{amsmath,amsfonts,amssymb,amsthm,mathtools}
\usepackage{bm,bbm}
\usepackage{graphicx}
\usepackage{subfig}
\usepackage{url}
\usepackage{nicefrac}
\usepackage[shortlabels]{enumitem}
\usepackage{natbib}
\usepackage{authblk}
\usepackage{tikz}
\usepackage[hypertexnames=false]{hyperref}
\usepackage{thmtools,thm-restate}
\usepackage{cleveref}

\newtheorem{theorem}{Theorem}[section]
\newtheorem{proposition}[theorem]{Proposition}
\newtheorem{lemma}[theorem]{Lemma}
\newtheorem{corollary}[theorem]{Corollary}
\newtheorem{definition}[theorem]{Definition}
\newtheorem{assumption}{Assumption}
\newtheorem{remark}[theorem]{Remark}

\crefname{assumption}{assumption}{assumptions}
\Crefname{assumption}{Assumption}{Assumptions}

\newcommand{\experimentgraphic}[1]{%
  \IfFileExists{#1}{\includegraphics[width=0.49\textwidth]{#1}}{%
    \fbox{\parbox[c][0.27\textwidth][c]{\dimexpr0.49\textwidth-2\fboxsep-2\fboxrule\relax}{%
      \centering\small Missing figure\\[2pt]\scriptsize\texttt{\detokenize{#1}}}}%
  }%
}

\newcommand{\ngrad}{\widehat{\nabla}}
\DeclareMathOperator*{\E}{\mathbb{E}}
\DeclareMathOperator{\sign}{sign}
\newcommand{\N}{\mathbb{N}}
\newcommand{\R}{\mathbb{R}}

\newcommand{\cA}{\mathcal{A}}
\newcommand{\cC}{\mathcal{C}}
\newcommand{\cH}{\mathcal{H}}
\newcommand{\cK}{\mathcal{K}}
\newcommand{\cO}{\mathcal{O}}
\newcommand{\cP}{\mathcal{P}}
\newcommand{\cS}{\mathcal{S}}

\newcommand{\cF}{\mathcal{F}}

\definecolor{labelkey}{rgb}{0,0.08,0.45}
\definecolor{refkey}{rgb}{0,0.6,0.0}
\definecolor{Brown}{rgb}{0.45,0.0,0.05}
\definecolor{dgreen}{rgb}{0.00,0.49,0.00}
\definecolor{dblue}{rgb}{0,0.08,0.75}

\hypersetup{
colorlinks,
linkcolor=dgreen,
citecolor=dblue
}

\numberwithin{equation}{section}

\title{ { \sffamily High-Probability Reproducibility of the Stochastic Subgradient Method} } 

\author[1]{Markus Engelund Dahl}
\author[1]{Andrea Paudice}
\author[1]{Clement Svendsen}

\affil[1]{\footnotesize Department of Computer Science, Aarhus University, Åbogade 34, Aarhus, 8200,  Denmark}

\date{}

\begin{document}
\maketitle

\begin{abstract}
In this paper, we establish high-probability reproducibility guarantees for the projected \emph{Stochastic subGradient Method} for a broad class of convex optimization problems. Specifically, we bound the squared distance between the outputs of two independent runs under conditionally sub-Gaussian deviations of the subgradient estimates, with logarithmic dependence on the inverse failure probability. Our analysis unifies the smooth and Lipschitz settings, allows \emph{biased} subgradient estimates, and applies to both the last iterate and arbitrary convex combinations of iterates. As applications, we derive joint optimization and reproducibility guarantees for the averaged clipped method under heavy-tailed noise and for the last iterate of the standard method with unbiased subgradient estimates under sub-Gaussian noise.
\end{abstract}

\vspace{1ex}
\allowdisplaybreaks

\section{Introduction}
\noindent The projected \emph{Stochastic subGradient Method} (SsGM) \citep{Ermoliev1969,Nemirovski1983} is a standard first-order algorithm for stochastic convex optimization. In this work, we focus on minimizing a convex $(L,M)$-smooth objective, a class encompassing smooth and Lipschitz functions \citep{Liu2024}, using stochastic subgradient information. Let $K$ denote the number of iterations. Under the assumption of unbiased stochastic subgradients with uniformly bounded variance, suitable choices of step sizes and output yield an expected optimization error of order $1/\sqrt{K}$ \citep{Nemirovski2009,Shamir2013,Jain2021}. This rate is information theoretically optimal for the general problem class considered here \citep{Raginsky2011,Agarwal2012}. However, such in-expectation guarantees do not directly provide sharp control over individual runs of the algorithm. This limitation is particularly relevant in large-scale settings, streaming scenarios, or whenever repeating the optimization is infeasible. High-probability guarantees address this issue by providing run-wise performance bounds. Such results typically require stronger assumptions on the stochastic gradients. In particular, under unbiased stochastic subgradients with conditionally sub-Gaussian noise, bounds of order $\sqrt{\log(2/\delta)/K}$ have been established for suitable step sizes and output choices \citep{Nemirovski2009,Harvey2019a,Jain2021,Liu2023a}, where $\delta\in(0,1)$ is the failure probability. Subsequent works considered more general exponentially tailed \citep{Eldowa2024,Liu2024} and polynomially tailed noise \citep{Eldowa2024}.

\noindent Beyond optimization error, the increasing societal impact of machine learning systems has brought additional desiderata to the forefront. One such property is \emph{reproducibility}: when an algorithm is run multiple times on independent samples drawn from the same distribution, the resulting solutions should be close. Reproducibility is especially important when the learned solution itself carries semantic meaning, for instance, when it serves as an explanation of a biological process or informs high-stakes decisions. While for strongly convex objectives control of the optimization error directly implies control of the distance between solutions, this implication no longer holds for general convex functions. The formal study of reproducibility in stochastic optimization was initiated by \citet{Ahn2022}, who analyzed the expected squared Euclidean distance between the outputs of two independent runs of SsGM. However, these in-expectation guarantees do not directly yield high-probability bounds with logarithmic dependence on
the inverse failure probability. Moreover, their stochastic gradient oracle model assumes unbiased estimates, excluding from the analysis practically important biased methods such as gradient clipping \citep{Pascanu2013}, truncation \citep{Nazin2019}, and many zeroth-order variants (see, e.g., \citet{Hu2016} for a discussion of the bias inherent in such methods).

\paragraph{Contributions.} \noindent We provide the following contributions.
\begin{itemize}
\item \noindent We establish a high-probability reproducibility guarantee for projected SsGM on arbitrary closed convex domains. The bound applies to convex $(L,M)$-smooth objectives, depends logarithmically on $1/\delta$, allows biased stochastic subgradients, and holds for both the last iterate and arbitrary convex combinations of iterates. See \Cref{thm:hp_reproducibility_SsGM}.

\item \noindent We formalize reproducible learnability in high probability and give sufficient query complexities for two settings. Under heavy-tailed noise with a bounded conditional $p$th moment, $p\in(1,2]$, projected clipped SsGM reproducibly learns convex Lipschitz objectives. Under sub-Gaussian noise, the last iterate of projected SsGM reproducibly learns convex $(L,M)$-smooth objectives. See \Cref{cor:clipping,cor:SsGM_last_iterate_rep_learner}.

\item \noindent We extend the analysis to constrained SMD under compatibility conditions on the objective, mirror map, and feasible set. The resulting bounds control the symmetrized Bregman divergence, including for convex combinations when that divergence is jointly convex. See \Cref{sec:mirror_extension,thm:hp_reproducibility_corrected}.
\end{itemize}
\noindent A Gaussian example shows that the stochastic term and its logarithmic dependence on $1/\delta$ cannot generally be improved. Further examples show that neither a fixed, horizon-independent positive step-size sequence nor a horizon-dependent constant step proportional to $K^{-1/2}$ guarantees vanishing last-iterate discrepancies; see \Cref{lem:gaussian_lower_bound,prp:infinite_horizon,prp:impossible_opt}. These examples do not exclude horizon-dependent, time-varying schedules. The tradeoff between optimization and reproducibility is also illustrated in \Cref{sec:experiments_appendix}.

\section{Related Work}
\noindent We review prior work on reproducibility in stochastic convex optimization and clarify the differences with closely related notions.
\paragraph{Reproducibility.}
\noindent Reproducibility in stochastic optimization was first formally studied by \citet{Ahn2022}, who derived in-expectation guarantees for SsGM.
Among their results, the most relevant to the present work concern unbiased stochastic gradients with uniformly bounded variance. They establish upper and lower bounds on the expected squared deviation between independent runs, revealing an inherent tradeoff between optimization error and reproducibility. Improving reproducibility can require additional iterations even after the target optimization accuracy is attainable. In contrast, our work establishes high-probability reproducibility guarantees for projected SsGM with biased stochastic gradients, and additionally extends the analysis to SMD under compatibility conditions. This enables reproducibility guarantees for robust optimization methods such as clipped SsGM. Our Gaussian examples show that familiar step-size choices can leave nonvanishing discrepancies with constant probability; the same examples also have nonvanishing expected squared discrepancies. Along a different line of work, \citet{Zhang2023} consider convex optimization problems in which subgradients are corrupted by deterministic errors (or where only the initialization is noisy). In this setting, they propose algorithms that simultaneously achieve optimal optimization error and reproducibility guarantees.
\paragraph{Related concepts.}
\noindent Finally, we clarify the distinction between reproducibility and related notions.
\emph{Replicability} \citep{Impagliazzo2022,Bun2023} requires exactly the same output with high probability on independent samples, typically when the two executions share the algorithm's internal random seed. Our notion instead controls the distance between outputs generated using independent oracle randomness. The different coupling of the runs should be kept in mind when comparing the two notions. \emph{Algorithmic stability} (see \citep{Bousquet2002,Shalev2010,Kutin2002} for a sample of different definitions), by contrast, quantifies the sensitivity of an algorithm to the replacement of a single data point in the training set, and is typically defined through its effect on predictions rather than through the distance between learned solutions.

\section{Projected SsGM: Setting and Results}\label{sec:SsGM_setting_results}
\paragraph{Notation.} \noindent Let $(\cH,\langle \cdot,\cdot\rangle)$ be a real separable Hilbert space with norm $\|\cdot\|$ induced by the inner product, and let $\cK \subseteq \cH$ be a nonempty closed convex subset. For any convex, lower semicontinuous function $f\colon\cH\to \R$ whose minimum on $\cK$ is attained, let $f^{\star}=\min_{x\in\cK}f(x)$ and let $x_{\star}\in\cK$ be a minimizer. When $f$ is clear from context, we define $\Delta(x) = f(x) - f^{\star}$ for $x\in\cK$. We denote by $\partial f(x)$ the subdifferential of $f$ at $x\in\cH$. We use $\nabla f(x)$ to denote a fixed Borel measurable selection from $\partial f(x)$; this notation does not presume differentiability. All oracle evaluations and algorithmic maps below are assumed measurable. For $k\geq 1$, we write $\E_{k-1}[\cdot]=\E[\cdot\mid\mathcal F_{k-1}]$, where $\mathcal F_{k-1}$ contains the history before the $k$th oracle call. We also write $[K]=\{1,\ldots,K\}$.

\noindent We start with projected SsGM. Let $x_1\in\cK$ be deterministic and let $\ngrad f_k(x_k)$ be the stochastic subgradient estimate returned at iteration $k$. The update is
\begin{equation}\label{eq:SsGM_update}
x_{k+1}=\Pi_{\cK}\bigl(x_k-\gamma_k\ngrad f_k(x_k)\bigr),
\end{equation}
where $\Pi_{\cK}$ is the metric projection onto $\cK$ and $(\gamma_k)$ is a deterministic non-increasing sequence of positive step sizes. No boundedness assumption is imposed on $\cK$.

\noindent To treat smooth and Lipschitz objectives together, we use the following notion from \citet{Liu2024}.
\begin{definition}[$(L,M)$-smoothness]
\noindent Let $L,M\geq0$. A convex function $f\colon\cH\to\R$ is $(L,M)$-smooth if, for every $x,y\in\cH$ and $g\in\partial f(x)$,
\[
f(y)\leq f(x)+\langle g,y-x\rangle+M\|y-x\|+\frac L2\|y-x\|^2.
\]
We denote by $\cF_{(L,M)}$ the class of convex $(L,M)$-smooth functions.
\end{definition}
\begin{remark}
\noindent Every convex $G$-Lipschitz function is $(0,2G)$-smooth, and every convex $(L,0)$-smooth function is $L$-smooth. Moreover, for $f\in\cF_{(0,M)}$ and $g\in\cF_{(L,0)}$, one has $f+g\in\cF_{(L,M)}$ \citep{Liu2024}. The $(0,M)$ condition alone does not bound the affine part of $f$; Lipschitz assumptions are stated separately when needed.
\end{remark}

\noindent We make the following assumption on the stochastic subgradient estimates.
\begin{assumption}[Biased sub-Gaussian stochastic gradients]\label{ass:biased_subgaussian_oracle}
\noindent Let
\[
\xi_k=\ngrad f_k(x_k)-\E_{k-1}[\ngrad f_k(x_k)],\qquad
b_k=\E_{k-1}[\ngrad f_k(x_k)]-\nabla f(x_k).
\]
For deterministic nonnegative sequences $(\beta_k)_{k=1}^K$ and $(\sigma_k)_{k=1}^K$, assume almost surely that
\[
\E_{k-1}[\xi_k]=0,\qquad \|b_k\|\leq\beta_k,
\]
and, whenever $\sigma_k>0$,
\[
\E_{k-1}\!\left[\exp\left(\frac{\|\xi_k\|^2}{\sigma_k^2}\right)\right]\leq2.
\]
When $\sigma_k=0$, we require $\xi_k=0$ almost surely.
\end{assumption}

\begin{theorem}[High-probability reproducibility for SsGM]\label{thm:hp_reproducibility_SsGM}
\noindent Let $f\in\cF_{(L,M)}$. Let $(x_k)_{k=1}^{K+1}$ and $(x'_k)_{k=1}^{K+1}$ be two runs of projected SsGM \eqref{eq:SsGM_update} with independent oracle randomness, the same initialization $x_1=x'_1$, and the same step sizes $\gamma_1,\ldots,\gamma_K$. When $L>0$, assume $\gamma_k\leq2/L$ for all $k$. Suppose both runs satisfy \Cref{ass:biased_subgaussian_oracle} with the same deterministic sequences $(\beta_k)$ and $(\sigma_k)$, and put
\[
V_K=\sum_{k=1}^K\gamma_k^2\sigma_k^2.
\]
Then, for every $\delta\in(0,1)$, with probability at least $1-\delta$,
\begin{equation}\label{eq:SsGM_reproducibility_bound}
\begin{aligned}
\|x_{K+1}-x'_{K+1}\|^2
&\leq\frac{208}{5}M^2\sum_{k=1}^K\gamma_k^2
+\frac{832}{15}L^2M^2\left(\sum_{k=1}^K\gamma_k^2\right)^2\\
&\quad+\frac{224}{3}\left(\sum_{k=1}^K\gamma_k\beta_k\right)^2
+\left(\frac{64}{3}+\frac{2560}{3}\log2\right)V_K\log\frac8\delta.
\end{aligned}
\end{equation}
On the same event, the bound also holds for
\[
\left\|\sum_{k=1}^{K+1}q_kx_k-\sum_{k=1}^{K+1}q_kx'_k\right\|^2
\]
for every probability vector $(q_1,\ldots,q_{K+1})$.
\end{theorem}

\noindent The theorem requires neither strong convexity of $f$ nor a bounded feasible set. The deterministic bias enters through $\bigl(\sum_k\gamma_k\beta_k\bigr)^2$, while the centered fluctuations contribute $V_K\log(8/\delta)$. In the unbiased smooth case ($M=0$), only the latter term remains. The same guarantee applies to averaging without any additional assumptions. An extension to non-Euclidean mirror descent is given separately in \Cref{sec:mirror_extension}.

\noindent While tightness of the full bound remains open, the following example shows that the term $V_K\log(1/\delta)$ cannot generally be improved, even when $L=M=0$ and the oracle is unbiased.
\begin{lemma}[Lower bound]\label{lem:gaussian_lower_bound}
\noindent For any deterministic positive step sizes and nonnegative parameters $(\sigma_k)_{k=1}^K$ with $V_K>0$, there is an unbiased oracle for $f\equiv0$ on $\R$ satisfying \Cref{ass:biased_subgaussian_oracle} such that the $(1-\delta)$ quantile $q_{1-\delta}$ of $|x_{K+1}-x'_{K+1}|^2$ for SsGM satisfies
\[
q_{1-\delta}=\frac34 V_K\left[\Phi^{-1}(1-\delta/2)\right]^2
=\Theta\big(V_K\log(1/\delta)\big),\qquad 0<\delta\leq\tfrac12,
\]
where $\Phi$ is the standard normal distribution function and the comparison constants are universal.
\end{lemma}
\begin{proof}
\noindent Take $\cK=\R$ and independent estimates $Z_k,Z'_k\sim N(0,3\sigma_k^2/8)$, with the zero estimate when $\sigma_k=0$. For $\sigma_k>0$,
$\E\exp(Z_k^2/\sigma_k^2)=2$. Starting both runs at zero gives
\[
x_{K+1}-x'_{K+1}\sim N\left(0,\frac34V_K\right).
\]
The displayed quantile formula follows exactly. The standard Gaussian tail asymptotic gives
$[\Phi^{-1}(1-\delta/2)]^2\sim2\log(1/\delta)$ as $\delta\downarrow0$. Continuity and positivity of the ratio extend this comparison to $0<\delta\leq1/2$.
\end{proof}

\noindent We also establish two limitations for the last iterate of SsGM. Both proofs are in \Cref{app: impossible}. The first concerns a single step-size sequence fixed independently of the horizon.
\begin{proposition}\label{prp:infinite_horizon}
\noindent There exist a convex function $f\colon\R\to\R$ and an unbiased Gaussian oracle such that, for every deterministic strictly positive sequence $(\gamma_k)_{k\geq1}$ and every $v>0$ satisfying $\sum_{k=1}^\infty\gamma_k^2\geq v$, two SsGM runs started at zero satisfy, for all sufficiently large $K$,
\[
\mathbb P\left(|x_{K+1}-x'_{K+1}|^2>\frac v4\right)\geq\frac35.
\]
\end{proposition}
\noindent This includes both constant and decreasing horizon-independent schedules. It does not rule out horizon-dependent schedules whose sum of squared step sizes tends to zero.

\noindent A constant step size proportional to $K^{-1/2}$ is a standard choice for optimal worst-case optimization guarantees for averaged SsGM \citep{Bach2024}. The next result shows that this scaling need not give vanishing reproducibility for the last iterate.
\begin{proposition}\label{prp:impossible_opt}
\noindent There exist a convex function $f\colon\R\to\R$ and an unbiased Gaussian oracle such that, for every $\gamma>0$ and $K\geq1$, two SsGM runs started at zero with $\gamma_k=\gamma K^{-1/2}$ for $k\in[K]$ satisfy
\[
\mathbb P\left(|x_{K+1}-x'_{K+1}|^2>\frac{\gamma^2}{2}\right)\geq\frac35.
\]
\end{proposition}
\noindent These examples concern the last iterate of SsGM with the specified step sizes, not all optimization algorithms. In particular, they do not establish optimality of the query complexities below. The constant-probability obstruction also implies a nonvanishing expected squared discrepancy, so the underlying tradeoff is not specific to high-probability guarantees.

\section{Proof of Theorem \ref{thm:hp_reproducibility_SsGM}}\label{sec: Main Theorem}

\noindent We compare each stochastic run to the same deterministic projected subgradient trajectory. This preserves the centered structure of the noise and separates the accumulated bias from the martingale fluctuations. The lemmas below are the Euclidean specializations of the results proved in \Cref{app: Big_proof}; their proofs also give the mirror-descent extension.

\noindent Throughout this section, the assumptions of \Cref{thm:hp_reproducibility_SsGM} prevail. Define
\begin{equation}\label{eq:exact_projected_trajectory}
y_1=x_1,\qquad y_{k+1}=\Pi_{\cK}\bigl(y_k-\gamma_k\nabla f(y_k)\bigr).
\end{equation}
For $n\in\{0,\ldots,K\}$, with empty sums equal to zero, put
\begin{align*}
M_n&=\sum_{k=1}^n\gamma_k^2\|\xi_k\|^2,\qquad V_n=\sum_{k=1}^n\gamma_k^2\sigma_k^2,\\
G_n&=-\sum_{k=1}^n\gamma_k\left\langle\xi_k,x_k-y_k-\gamma_k\bigl(\nabla f(x_k)-\nabla f(y_k)\bigr)\right\rangle.
\end{align*}
The starting point is nonexpansivity of the projection:
\[
\|x_{k+1}-y_{k+1}\|^2
\leq\bigl\|x_k-y_k-\gamma_k(\nabla f(x_k)-\nabla f(y_k))-\gamma_kb_k-\gamma_k\xi_k\bigr\|^2.
\]
Expanding this square and using convexity, $(L,M)$-smoothness, and $\gamma_k\leq2/L$ when $L>0$ gives the following decomposition.

\begin{lemma}[Error decomposition]\label{lem:pathwise_stability_exact_trajectory}
\noindent It holds that
\begin{align*}
\sup_{1\leq i\leq K+1}\|x_i-y_i\|^2
&\leq\frac{36}{5}M^2\sum_{k=1}^K\gamma_k^2
+\frac{48}{5}L^2M^2\left(\sum_{k=1}^K\gamma_k^2\right)^2\\
&\quad+14\left(\sum_{k=1}^K\gamma_k\beta_k\right)^2
+4M_K+4\sup_{1\leq j\leq K}(G_j)_+.
\end{align*}
\end{lemma}

\noindent The two remaining random terms are controlled as follows.
\begin{lemma}[Quadratic noise term]\label{lem:quadratic_noise_term}
\noindent For every $\delta\in(0,1)$,
\[
\mathbb P\left(M_K\leq V_K\log\frac2\delta\right)\geq1-\delta.
\]
\end{lemma}
\begin{lemma}[Maximal term]\label{lem:martingale_term}
\noindent For every $\delta\in(0,1)$, with probability at least $1-\delta$,
\begin{align*}
\sup_{1\leq j\leq K}(G_j)_+
&\leq\frac1{16}\sup_{1\leq i\leq K+1}\|x_i-y_i\|^2
+\frac3{20}M^2\sum_{k=1}^K\gamma_k^2
+\frac15L^2M^2\left(\sum_{k=1}^K\gamma_k^2\right)^2
+40\log(2)V_K\log\frac1\delta.
\end{align*}
\end{lemma}
\noindent The quadratic term is controlled directly by the exponential moment assumption. For the maximal martingale term, an exponential supermartingale and Ville's inequality yield a small multiple of the same maximal discrepancy that appears in the decomposition. Absorbing it avoids an a priori bound on the iterates.

\begin{proof}{\Cref{thm:hp_reproducibility_SsGM}}
\noindent Fix $\eta\in(0,1)$. Apply \Cref{lem:quadratic_noise_term,lem:martingale_term}, each with failure probability $\eta/2$, in \Cref{lem:pathwise_stability_exact_trajectory}. Absorbing the resulting quarter of the maximal discrepancy gives, with probability at least $1-\eta$,
\begin{align*}
\sup_{1\leq i\leq K+1}\|x_i-y_i\|^2
&\leq\frac{52}{5}M^2\sum_{k=1}^K\gamma_k^2
+\frac{208}{15}L^2M^2\left(\sum_{k=1}^K\gamma_k^2\right)^2\\
&\quad+\frac{56}{3}\left(\sum_{k=1}^K\gamma_k\beta_k\right)^2
+\left(\frac{16}{3}+\frac{640}{3}\log2\right)V_K\log\frac4\eta.
\end{align*}
Apply the same argument to the second run, using the same $(y_k)$, and take $\eta=\delta/2$. A union bound gives both bounds with probability at least $1-\delta$. On this event, for every $i\leq K+1$,
\[
\|x_i-x'_i\|^2\leq2\|x_i-y_i\|^2+2\|x'_i-y_i\|^2.
\]
Multiplying the one-run bound by four yields \eqref{eq:SsGM_reproducibility_bound}, simultaneously for all iterates. For every probability vector $q$, convexity of the squared norm gives
\[
\left\|\sum_{i=1}^{K+1}q_i(x_i-x'_i)\right\|^2
\leq\sum_{i=1}^{K+1}q_i\|x_i-x'_i\|^2,
\]
which is bounded by the same quantity on this event.
\end{proof}

\section{Reproducible Learnability}\label{sec:reproducible_learnability}
\noindent In this section, we introduce a notion of \emph{reproducible learnability} for classes of stochastic optimization problems. Reproducibility alone is not a meaningful learning objective: an algorithm that always outputs the same point is perfectly reproducible but need not optimize the objective. We therefore consider reproducibility jointly with optimization accuracy and give sufficient query complexities for achieving both. Our main high-probability result yields such guarantees for clipped SsGM and for the last iterate of projected SsGM.

\paragraph{Setup.} \noindent We consider oracles $\cO=(\cO_i)_{i\geq1}$, where each $\cO_i$ is a stochastic process indexed by $\cK$ and taking values in a measurable space $\cS$. Algorithms take an oracle and an integer $K$ as inputs and return
\[
\cA(\cO,K)=h(\cO_1(x_1),\ldots,\cO_K(x_K))\in\cK,
\]
where $h$ is measurable, $x_1\in\cK$ is a fixed initial query, and
\begin{align*}
x_2&=\cA_1(\cO_1(x_1)),\\
x_3&=\cA_2(\cO_1(x_1),\cO_2(x_2)),\\
&\ \vdots\\
x_{K+1}&=\cA_K(\cO_1(x_1),\ldots,\cO_K(x_K)).
\end{align*}
Each $\cA_i$ is measurable and maps into $\cK$. The maps may depend on $K$ and on the fixed parameters defining the problem class. Projected SsGM fits this framework with $\cO_k=\ngrad f_k$, the updates in \eqref{eq:SsGM_update}, and an output equal to the last iterate or a convex combination of the iterates.

\begin{definition}[Reproducibly learnable]\label{def:reproducible_learnability}
\noindent Fix $\cK$. Let $\cF$ be a class of convex objectives with attained minima on $\cK$, and for each $f\in\cF$ let $\cP_f$ be a nonempty family of admissible oracle laws for $f$. Write $\cP=(\cP_f)_{f\in\cF}$.
We say that $(\cF,\cP)$ is reproducibly learnable by an algorithm $\cA$ if, for every $\varepsilon,\tau>0$ and $\delta\in(0,1)$, there exists $K=K(\varepsilon,\tau,\delta)\in\N$ such that, for every $f\in\cF$ and every $P\in\cP_f$, two independent oracles $\cO,\cO'\sim P$ satisfy
\[
\mathbb P\left(
\Delta(\cA(\cO,K))\leq\varepsilon,
\quad\|\cA(\cO,K)-\cA(\cO',K)\|^2\leq\tau
\right)\geq1-\delta.
\]
The smallest such $K$ is the query complexity of $\cA$ for this class.
\end{definition}
\noindent All parameters defining the class are fixed before $\varepsilon,\tau,\delta$ are chosen. In particular, the examples below impose common bounds on the noise and on the initial distance to a minimizer. Their query complexities are upper bounds, not matching characterizations. Constants hidden by $O(\cdot)$ may depend on the fixed exponents $p,\alpha,\theta$, but not on the other displayed parameters.

\subsection{Examples}\label{sec: examples}
\paragraph{Clipping.}
\noindent A common approach to obtaining high-probability optimization guarantees under noise heavier than sub-Gaussian is \emph{gradient clipping} \citep{Gorbunov2020,Gorbunov2021,Nguyen2023,Sadiev2023,Parletta2024}. Denote by $\widetilde\nabla f_k(x_k)$ the unbiased estimate at step $k$, and let $P_\lambda$ be the projection onto $B_\lambda(0)$, where $\lambda>0$. The clipped estimate is
\[
\ngrad f_k(x_k)=P_\lambda\widetilde\nabla f_k(x_k).
\]
We use a radius constant within the run but depending on the horizon $K$. The estimate has norm at most $\lambda$, so its centered version has norm at most $2\lambda$. In the convention of \Cref{ass:biased_subgaussian_oracle}, it is therefore sub-Gaussian with squared parameter $4\lambda^2/\log2$. We write $t_+=\max\{0,t\}$.

\begin{lemma}\label{lem: bias_clip}
\noindent Let $X$ be an integrable $\cH$-valued random variable with $\E X=\mu$ and $\E\|X-\mu\|^p\leq\sigma^p$ for $p\in(1,2]$. For $\lambda>0$,
\[
\|\E[P_\lambda X]-\mu\|
\leq4\left(\lambda^{1-p}(\sigma^p+\sigma\|\mu\|^{p-1})+(\|\mu\|-\lambda)_+\right).
\]
\end{lemma}
\noindent For a convex $M$-Lipschitz objective and $\lambda\geq2M$, this gives the deterministic conditional bias bound
\[
\beta_k\leq4\lambda^{1-p}(\sigma^p+\sigma M^{p-1}),
\]
provided the moment condition holds conditionally. Specifically, we assume almost surely, for every $k$,
\begin{equation}\label{eq:conditional_p_moment}
\E_{k-1}[\widetilde\nabla f_k(x_k)]=\nabla f(x_k),\qquad
\E_{k-1}\!\left[\|\widetilde\nabla f_k(x_k)-\nabla f(x_k)\|^p\right]\leq\sigma^p.
\end{equation}
These assumptions are imposed on both independent runs.

\begin{corollary}\label{cor:clipping}
\noindent Fix $p\in(1,2]$, $M,\sigma\geq0$, and $R\geq1$. Consider convex $M$-Lipschitz objectives with a minimizer $x_\star\in\cK$ satisfying $\|x_\star-x_1\|\leq R$, and oracle laws satisfying \eqref{eq:conditional_p_moment}. Let
\[
\alpha\in\left(\frac{p+1}{2p},1\right),\qquad
\theta\in\left(\frac{1-\alpha}{p-1},\alpha-\frac12\right).
\]
Then projected clipped SsGM, with step sizes $\gamma_k=K^{-\alpha}$, clipping radii $\lambda_k=K^\theta$, and output
$\overline x_K=K^{-1}\sum_{k=1}^Kx_k$, is a reproducible learner for this class. Its query complexity is at most
\[
O\left(1+M^{1/\theta}+\cC_1+\cC_2\right),
\]
where, writing $\ell_\delta=\log(16/\delta)$,
\begin{align*}
\cC_1={}&\left(\frac{M^2}{\tau}\right)^{\frac1{2\alpha-1}}
+\left(\frac{\ell_\delta}{\tau}\right)^{\frac1{2(\alpha-\theta)-1}}+\left(\frac{(\sigma^p+\sigma M^{p-1})^2}{\tau}\right)^{\frac1{2\alpha+2(p-1)\theta-2}},
\end{align*}
and
\begin{align*}
\cC_2={}&\left(\frac{R^2}{\varepsilon}\right)^{\frac1{1-\alpha}}
+\left(\frac{a_p^2}{\varepsilon}\right)^{\frac1{\alpha-1+2(p-1)\theta}}
+\left(\frac{b_p^2}{\varepsilon}\right)^{\frac1{3\alpha-1-2(2-p)\theta}}+\left(\frac{\ell_\delta^2}{\varepsilon}\right)^{\frac1{1+\alpha-2\theta}}
+\left(\frac{b_p\ell_\delta}{\varepsilon}\right)^{\frac1{\alpha-(2-p)\theta}},
\end{align*}
with $a_p=2^{p-1}\sigma^p$ and $b_p=2^{p-1}(\sigma^p+M^p)$.
\end{corollary}
\begin{remark}
\noindent For fixed problem parameters and confidence, the preceding upper bound simplifies, as $\varepsilon,\tau\downarrow0$, to
\[
O\left(
\tau^{-\frac1{2(\alpha-\theta)-1}}
+\tau^{-\frac1{2\alpha+2(p-1)\theta-2}}
+\varepsilon^{-\frac1{1-\alpha}}
\right).
\]
Balancing the two exponents involving $\tau$ gives $\theta=1/(2p)$, which belongs to the stated interval. The resulting upper bound is
\[
O\left(\tau^{-\frac1{2\alpha-(p+1)/p}}+\varepsilon^{-\frac1{1-\alpha}}\right).
\]
Within these guarantees, smaller $\alpha$ improves the dependence on optimization accuracy, while larger $\alpha$ improves the dependence on reproducibility. We do not claim that this upper-bound tradeoff is optimal.
\end{remark}

\paragraph{Unbiased last iterate.}
\noindent Returning the last iterate is often preferred because of its simplicity. The next corollary shows that the last iterate of projected SsGM is a reproducible learner under sub-Gaussian noise. Its proof is in \Cref{app:unbiased_SsGM}.
\begin{corollary}\label{cor:SsGM_last_iterate_rep_learner}
\noindent Fix $\cK$, $L,M,\sigma,R\geq0$, and $\alpha\in(1/2,1)$. Consider the class of instances satisfying the assumptions of \Cref{thm:hp_reproducibility_SsGM}, with $\beta_k=0$, $\sigma_k=\sigma\geq0$, and a minimizer $x_\star\in\cK$ such that $\|x_\star-x_1\|\leq R$. With $\gamma_k=K^{-\alpha}$, last-iterate projected SsGM is a reproducible learner for this class, with query complexity at most
\begin{equation}\label{eq:SsGM_last_iterate_complexity}
O\left(1+L^{1/\alpha}+\cC_1+\cC_2\right),
\end{equation}
where
\begin{align*}
\cC_1&=\left(\frac{M^2+\sigma^2\log(16/\delta)}{\tau}+\frac{LM}{\sqrt\tau}\right)^{\frac1{2\alpha-1}},\\
\cC_2&=\frac{LR^2}{\varepsilon}
+\left(\frac{R^2}{\varepsilon}\right)^{\frac1{1-\alpha}}
+\left(\frac{Q_\delta}{\varepsilon}\log\left(e+\frac{Q_\delta}{\varepsilon}\right)\right)^{\frac1\alpha},\\
Q_\delta&=M^2+\sigma^2\bigl(1+2\log(4/\delta)\bigr).
\end{align*}
\end{corollary}
\begin{remark}
\noindent For fixed problem parameters and confidence, as $\varepsilon,\tau\downarrow0$ the upper bound simplifies to
\[
O\left(\tau^{-\frac1{2\alpha-1}}+\varepsilon^{-\frac1{1-\alpha}}\right).
\]
Here the logarithmic last-iterate term is of lower order because $\alpha>1/2$.
\end{remark}

\section{Extension to Stochastic Mirror Descent}\label{sec:mirror_extension}

\noindent We now extend the projected-SsGM analysis to symmetrized Bregman divergences. The additional assumptions in this section concern the interaction of the mirror map with the objective and the feasible set. They hold automatically in the Euclidean case, but not for arbitrary mirror maps and domains.

\noindent Let $\psi\colon U\to\R$ be a continuously Fr\'echet differentiable, $1$-strongly convex function on an open convex set $U\subseteq\cH$ containing $\cK$. Thus
\[
\psi(x)\geq\psi(y)+\langle\nabla\psi(y),x-y\rangle+\frac12\|x-y\|^2
\quad (x,y\in U).
\]
The Bregman divergence induced by $\psi$ is
$D_\psi(x,y)=\psi(x)-\psi(y)-\langle\nabla\psi(y),x-y\rangle$.
We denote its symmetrization by
$\overline D_\psi(x,y)=D_\psi(x,y)+D_\psi(y,x)$, and use the identity
\[
\overline D_\psi(x,y)=\langle\nabla\psi(x)-\nabla\psi(y),x-y\rangle.
\]

\noindent The stochastic mirror descent (SMD) update is defined as follows. Let $x_1\in\cK$ be deterministic and let $\ngrad f_k(x_k)$ be the stochastic subgradient estimate returned at iteration $k$. The update is
\begin{equation}\label{eq:smd_update}
x_{k+1}=\arg\min_{x\in\cK}
\left\{\langle\ngrad f_k(x_k),x\rangle+\frac{1}{\gamma_k}D_\psi(x,x_k)\right\},
\end{equation}
where $(\gamma_k)$ is a deterministic non-increasing sequence of positive step sizes. The minimizer exists and is unique: the minimized function, extended by $+\infty$ outside $\cK$, is proper, lower semicontinuous, strongly convex, and coercive. Its first-order optimality condition is
\[
\nabla\psi(x_k)-\gamma_k\ngrad f_k(x_k)-\nabla\psi(x_{k+1})
\in N_{\cK}(x_{k+1}),
\]
where
\[
N_{\cK}(x)=\{n\in\cH:\langle n,z-x\rangle\leq0\text{ for every }z\in\cK\}
\]
is the normal cone. For $\psi=\frac12\|\cdot\|^2$, \eqref{eq:smd_update} reduces to projected SsGM \eqref{eq:SsGM_update}.

\begin{assumption}[Compatibility]\label{ass:mirror_compatibility}
\noindent For every $x,y\in U$,
\[
\left\langle\nabla f(x)-\nabla f(y),\nabla\psi(x)-\nabla\psi(y)\right\rangle
\geq\left\langle\nabla f(x)-\nabla f(y),x-y\right\rangle.
\]
\end{assumption}
\begin{assumption}[Compatibility with the constraint set]\label{ass:constraint_compatibility}
\noindent For every $x,y\in\cK$, $n\in N_{\cK}(x)$, and $m\in N_{\cK}(y)$,
\[
\langle\nabla\psi(x)-\nabla\psi(y),n-m\rangle\geq0.
\]
\end{assumption}
\noindent The first condition controls the objective's contribution to the dual distance, while the second controls the effect of the constraint. Both hold for $\psi=\frac12\|\cdot\|^2$ on every closed convex domain. In $\R^d$, they also hold when $f$ and $\psi$ are separable in the same orthonormal coordinates and $\cK$ is a box in those coordinates. Further sufficient conditions and their proofs are given in \Cref{sec:proof_of_conditions_for_mirror_compatibility}.

\begin{theorem}[High-probability reproducibility for compatible SMD]\label{thm:hp_reproducibility_corrected}
\noindent Let $f\in\cF_{(L,M)}$ and suppose \Cref{ass:mirror_compatibility,ass:constraint_compatibility} hold. Let $(x_k)_{k=1}^{K+1}$ and $(x'_k)_{k=1}^{K+1}$ be two runs of SMD with independent oracle randomness, the same initialization $x_1=x'_1$, and the same step sizes $\gamma_1,\ldots,\gamma_K$. When $L>0$, assume $\gamma_k\leq2/L$ for all $k$. Suppose both runs satisfy \Cref{ass:biased_subgaussian_oracle} with the same deterministic sequences $(\beta_k)$ and $(\sigma_k)$, and let $V_K=\sum_{k=1}^K\gamma_k^2\sigma_k^2$.
Then, for every $\delta\in(0,1)$, with probability at least $1-\delta$, the bound \eqref{eq:SsGM_reproducibility_bound} holds with its left-hand side replaced by
\[
\overline D_\psi(x_{K+1},x'_{K+1}).
\]
If $\overline D_\psi$ is jointly convex on $\cK\times\cK$, then on the same event the same right-hand side bounds
\[
\overline D_\psi\left(\sum_{k=1}^{K+1}q_kx_k,\sum_{k=1}^{K+1}q_kx'_k\right)
\]
for every probability vector $(q_1,\ldots,q_{K+1})$.
\end{theorem}
\noindent The proof, given in \Cref{app: Big_proof}, follows the same three-lemma argument as in \Cref{sec: Main Theorem}, with $\|x_i-y_i\|^2$ replaced by $\|\nabla\psi(x_i)-\nabla\psi(y_i)\|^2$. Constraint compatibility gives the required one-step inequality, while objective compatibility controls its deterministic part. Strong convexity then yields
\begin{equation}\label{eq: divergence_dual}
D_\psi(x,y)\leq\overline D_\psi(x,y)
=\langle\nabla\psi(x)-\nabla\psi(y),x-y\rangle
\leq\|\nabla\psi(x)-\nabla\psi(y)\|^2.
\end{equation}
The constants and step-size restriction are unchanged.

\begin{remark}[A nonquadratic constrained example]\label{rem:main_theorem}
\noindent Take
\[
U=(0,1)^d,\qquad\cK=[a,b]^d,\qquad
\psi(x)=\sum_{i=1}^dx_i\log x_i,\qquad0<a<b<1.
\]
Then $\nabla^2\psi(x)=\operatorname{diag}(1/x_i)\succeq I$ on $U$, and constraint compatibility holds by the box structure. If $f$ is separable in the same coordinates, objective compatibility also holds. The associated divergence is
\[
D_\psi(x,y)=\sum_{i=1}^d\left(x_i\log\frac{x_i}{y_i}-x_i+y_i\right).
\]
Each summand is jointly convex as a perspective of a convex function plus a linear term, so $\overline D_\psi$ is jointly convex as well. Thus both the last-iterate and averaging guarantees apply. This example concerns a positive box, not the probability simplex; entropic SMD on the simplex is not covered by the present compatibility argument.
\end{remark}

\noindent For a fixed $\psi$, we say that $(\cF,\cP,D_\psi)$ is reproducibly learnable when the squared distance in \Cref{def:reproducible_learnability} is replaced by $\overline D_\psi$, with all other quantifiers unchanged. The last-iterate corollary extends as follows.
\begin{corollary}\label{cor:smd_last_iterate_rep_learner}
\noindent Fix $\cK,\psi$, $L,M,\sigma,R\geq0$, and $\alpha\in(1/2,1)$. Consider the class of instances satisfying the assumptions of \Cref{thm:hp_reproducibility_corrected}, with $\beta_k=0$, $\sigma_k=\sigma$, and a minimizer $x_\star\in\cK$ such that $D_\psi(x_\star,x_1)\leq R^2$. With $\gamma_k=K^{-\alpha}$, last-iterate SMD is a reproducible learner for $(\cF,\cP,D_\psi)$, with the same query-complexity upper bound \eqref{eq:SsGM_last_iterate_complexity} and the same expressions for $\cC_1,\cC_2,Q_\delta$ as in \Cref{cor:SsGM_last_iterate_rep_learner}.
\end{corollary}
\noindent The shared proof of the two last-iterate corollaries is given in \Cref{app:unbiased_SMD}.

\section{Conclusion and Future Directions}
\noindent We established high-probability reproducibility guarantees for projected SsGM on closed convex domains, allowing biased stochastic subgradients. Applications give sufficient query complexities for reproducible learning with clipped gradients under heavy-tailed noise and with the last iterate under sub-Gaussian noise. We also extended the analysis to constrained SMD under compatibility conditions on the objective, mirror map, and feasible set. Complementary Gaussian examples show that standard step-size choices need not yield vanishing last-iterate discrepancies, but do not establish optimality of our query complexities. Determining optimal query complexities for reproducible learning remains an important question. Further directions include relaxing the noise assumptions and the compatibility conditions for the mirror-descent extension, and studying reproducibility for sequences of objectives in online learning.

\section*{Acknowledgments}
The work of Markus Engelund Dahl and Clement Svendsen is supported by the European Union (ERC, TUCLA, 101125203). Views and opinions expressed are those of the authors only and do not necessarily reflect those of the European Union or the European Research Council. Neither the European Union nor the granting authority can be held responsible for them.

\IfFileExists{refs.bib}{%
  \bibliographystyle{plainnat}
  \bibliography{refs}%

@article{Agarwal2012,
author={Agarwal, Alekh and Bartlett, Peter L. and Ravikumar, Pradeep and Wainwright, Martin J.},
title={Information-Theoretic Lower Bounds on the Oracle Complexity of Stochastic Convex Optimization}, 
journal={IEEE Transactions on Information Theory}, 
year={2012},
volume={58},
number={5},
pages={3235-3249},
}

@article{Ahn2022,
title={Reproducibility in optimization: Theoretical framework and limits},
author={Ahn, Kwangjun and Jain, Prateek and Ji, Ziwei and Kale, Satyen and Netrapalli, Praneeth and Shamir, Gil I},
journal={Advances in Neural Information Processing Systems},
volume={35},
pages={18022--18033},
year={2022}
}

@book{Bach2024,
title={Learning theory from first principles},
author={Bach, Francis},
year={2024},
publisher={MIT press}
}

@article{Bousquet2002,
author={Olivier Bousquet and Andr{\'{e}} Elisseeff},
title={Stability and Generalization},
journal={J. Mach. Learn. Res.},
volume={2},
pages={499--526},
year={2002}
}

@inproceedings{Bun2023,
author={Mark Bun and Marco Gaboardi and Max Hopkins and Russell Impagliazzo and Rex Lei and Toniann Pitassi and Satchit Sivakumar and Jessica Sorrell},
title={Stability Is Stable: Connections between Replicability, Privacy, and Adaptive Generalization},
booktitle={Proceedings of the 55th Annual {ACM} Symposium on Theory of Computing},
year={2023}
}

@inproceedings{Eldowa2024,
title={General Tail Bounds for Non-Smooth Stochastic Mirror Descent},
author={Eldowa, Khaled and Paudice, Andrea},
booktitle={Proceedings of the 27-th International Conference on Artificial Intelligence and Statistics},
pages={3205--3213},
year={2024}
}

@article{Ermoliev1969,
title={On the method of generalized stochastic gradients and quasi-{F}\'ejer sequences},
author={Ermol'ev, Yu. M.},
journal={Cybernetics},
Volume = {5},
pages={208--220},
year={1969}
}

@inproceedings{Gorbunov2020,
title={Stochastic optimization with heavy-tailed noise via accelerated gradient clipping},
author={Gorbunov, Eduard and Danilova, Marina and Gasnikov, Alexander},
booktitle={Proceedings of the 34th Annual Conference on Neural Information Processing Systems},
pages={15042--15053},
year={2020}
}

@article{Gorbunov2021,
title={Near-Optimal High Probability Complexity Bounds for Non-Smooth Stochastic Optimization with Heavy-Tailed Noise},
author={Gorbunov, Eduard and Danilova, Marina and Shibaev, Innokentiy and Dvurechensky, Pavel and Gasnikov, Alexander},
journal={arXiv preprint arXiv:2106.05958},
year={2021}
}

@inproceedings{Liu2023a,
title={High probability convergence of stochastic gradient methods},
author={Liu, Zijian and Nguyen, Ta Duy and Nguyen, Thien Hang and Ene, Alina and Nguyen, Huy},
booktitle={Proceedings of the 40-th International Conference on Machine Learning},
pages={21884--21914},
year={2023},
}

@inproceedings{Liu2024,
author={Liu, Zijian and Zhou, Zhengyuan},
title={Revisiting the last-iterate convergence of stochastic gradient methods},
booktitle={Proceedings of the 12-th International Conference on Learning Representations (to appear)},
year={2024}
}

@inproceedings{Kutin2002,
author={Samuel Kutin and Partha Niyogi},
title={Almost-everywhere Algorithmic Stability and Generalization Error},
booktitle={Proceedings of the 18th Conference in Uncertainty in Artificial Intelligence},
year={2002}
}

@inproceedings{Harvey2019a,
title={Tight analyses for non-smooth stochastic gradient descent},
author={Harvey, Nicholas J.A. and Liaw, Christopher and Plan, Yaniv and Randhawa, Sikander},
booktitle={Proceedinds of the 32nd International Conference on Computational Learning Theory},
pages={1579--1613},
year={2019}
}

@inproceedings{Hu2016,
author={Xiaowei Hu and Prashanth L. A. and Andr{\'{a}}s Gy{\"{o}}rgy and Csaba Szepesv{\'{a}}ri},
title={(Bandit) Convex Optimization with Biased Noisy Gradient Oracles},
booktitle={Proceedings of the 19th International Conference on Artificial Intelligence and Statistics},
year={2016}
}

@inproceedings{Impagliazzo2022,
author={Russell Impagliazzo and Rex Lei and Toniann Pitassi and Jessica Sorrell},
title={Reproducibility in learning},
booktitle={54th Annual {ACM} {SIGACT} Symposium on Theory of Computing},
year={2022}
}

@article{Jain2021,
title = {Making the Last Iterate of SGD Information Theoretically Optimal},
author = {Jain, Prateek and Nagaraj, Dheeraj M. and Netrapalli, Praneeth},
journal = {SIAM Journal on Optimization},
volume = {31},
number = {2},
pages = {1108-1130},
year = {2021},
}

@article{Nazin2019,
title={Algorithms of robust stochastic optimization based on mirror descent method},
author={Nazin, Alexander V. and Nemirovsky, Arkadi S. and Tsybakov, Alexandre B. and Juditsky, Anatoli B.},
journal={Automation and Remote Control},
volume={80},
number={9},
pages={1607--1627},
year={2019},
publisher={Springer}
}

@book{Nemirovski1983,
title={Problem complexity and method efficiency in optimization},
author={Nemirovskij, Arkadij Semenovi{\v{c}} and Yudin, David Borisovich},
year={1983},
publisher={Wiley-Interscience}
}

@article{Nemirovski2009,
author = {Nemirovski, A. and Juditsky, A. and Lan, G. and Shapiro, A.},
title = {Robust Stochastic Approximation Approach to Stochastic Programming},
journal = {SIAM Journal on Optimization},
volume = {19},
number = {4},
pages = {1574-1609},
year = {2009}
}

@inproceedings{Nguyen2023,
author={Nguyen, Ta Duy and Ene, Alina and Nguyen, Huy L.},
title={Improved Convergence in High Probability of Clipped Gradient Methods with Heavy Tails},
booktitle={Proceedings of the 37th Annual Conference on Neural Information Processing Systems (to appear)},
year={2023}
}

@inproceedings{Pascanu2013,
author={Razvan Pascanu and Tom{\'{a}}s Mikolov and Yoshua Bengio},
title={On the difficulty of training recurrent neural networks},
booktitle={Proceedings of the 30th International Conference on Machine Learning},
year={2013},
}

@article{Parletta2024,
author={D. A. Parletta and A. Paudice and M. Pontil and S. Salzo},
title={High proability bounds for stochastic subgradient schemes with heavy-tailed noise},
journal={SIAM Journal on Mathematics of Data Science (to appear)},
year={2024}
}

@misc{Parletta2025,
author={Parletta, Daniela Angela and Paudice, Andrea and Salzo, Saverio},
title={An Improved Analysis of the Clipped Stochastic subGradient Method under Heavy-Tailed Noise},
year={2025},
eprint={2410.00573},
archivePrefix={arXiv},
url={https://arxiv.org/abs/2410.00573}
}

@article{Raginsky2011,
author={Maxim Raginsky and Alexander Rakhlin},
title={Information-Based Complexity, Feedback and Dynamics in Convex Programming},
journal={{IEEE} Trans. Inf. Theory},
volume={57},
pages={7036--7056},
year={2011}
}

@inproceedings{Sadiev2023,
title={High-probability bounds for stochastic optimization and variational inequalities: the case of unbounded variance},
author={Sadiev, Abdurakhmon and Danilova, Marina and Gorbunov, Eduard and Horv{\'a}th, Samuel and Gidel, Gauthier and Dvurechensky, Pavel and Gasnikov, Alexander and Richt{\'a}rik, Peter},
booktitle={Proceedings of the 40-th International Conference on Machine Learning},
year={2023}
}

@article{Shalev2010,
title={Learnability, stability and uniform convergence},
author={Shalev-Shwartz, Shai and Shamir, Ohad and Srebro, Nathan and Sridharan, Karthik},
journal={The Journal of Machine Learning Research},
volume={11},
pages={2635--2670},
year={2010}
}

@inproceedings{Shamir2013,
title={Stochastic Gradient Descent for Non-smooth Optimization: Convergence Results and Optimal Averaging Schemes},
author={Shamir, Ohad and Zhang, Tong},
booktitle={Proceedings of the 30th International Conference on Machine Learning},
year={2013}
}

@book{Steinwart2008,
title={Support vector machines},
author={Steinwart, Ingo and Christmann, Andreas},
year={2008},
publisher={Springer Science \& Business Media}
}

@article{Stone1985,
title={Additive regression and other nonparametric models},
author={Stone, Charles J},
journal={The annals of Statistics},
pages={689--705},
year={1985}
}

@article{Zhang2023,
title={Optimal guarantees for algorithmic reproducibility and gradient complexity in convex optimization},
author={Zhang, Liang and Yang, Junchi and Karbasi, Amin and He, Niao},
journal={Advances in Neural Information Processing Systems},
volume={36},
pages={17527--17566},
year={2023}
}

@book{Ville1939,
  author    = {Ville, Jean},
  title     = {{\'E}tude critique de la notion de collectif},
  publisher = {Gauthier-Villars},
  address   = {Paris},
  year      = {1939}
}

@article{Howard2020,
  author  = {Howard, Steven R. and Ramdas, Aaditya and McAuliffe, Jon and Sekhon, Jasjeet},
  title   = {Time-uniform Chernoff bounds via nonnegative supermartingales},
  journal = {Probability Surveys},
  volume  = {17},
  pages   = {257--317},
  year    = {2020},
  doi     = {10.1214/18-PS321}
}
}{%
  \PackageWarningNoLine{reproducibility}{Missing refs.bib; bibliography omitted}%
}

\newpage

\appendix
\crefalias{section}{appendix}

\section{Proofs of the Reproducibility Bounds}\label{app: Big_proof}

\noindent We prove the lemmas in the general mirror-descent setting and then establish \Cref{thm:hp_reproducibility_corrected}. Taking $\psi=\frac12\|\cdot\|^2$ makes both compatibility conditions automatic and gives the three Euclidean lemmas used in the proof of \Cref{thm:hp_reproducibility_SsGM}. No additional geometric assumptions are needed for projected SsGM.

\noindent We first record a consequence of global $(L,M)$-smoothness.
\begin{lemma}\label{lem:LM_smooth}
\noindent Let $f\colon\cH\to\R$ be convex and $(L,M)$-smooth. For every $x,y\in\cH$ and every $g_x\in\partial f(x)$, $g_y\in\partial f(y)$,
\[
\|g_x-g_y\|^2-L\langle g_x-g_y,x-y\rangle
\leq3M^2+2LM\|x-y\|.
\]
When $L=0$, the stronger inequality $\|g_x-g_y\|\leq M$ holds.
\end{lemma}
\begin{proof}
\noindent First suppose $L=0$. By convexity at $y$ and $(0,M)$-smoothness at $x$, for every $z\in\cH$,
\[
f(y)+\langle g_y,z-y\rangle
\leq f(z)
\leq f(x)+\langle g_x,z-x\rangle+M\|z-x\|.
\]
Setting $z=x+tu$ for a unit vector $u$, dividing by $t>0$, and letting $t\to\infty$ gives $\langle g_y-g_x,u\rangle\leq M$. Taking the supremum over $u$ proves the claim.

\noindent Now suppose $L>0$, and set $a=\|g_x-g_y\|$. If $a\leq M$, the desired inequality follows from monotonicity of the subdifferential. Otherwise define
$\phi(z)=f(z)-\langle g_x,z\rangle$. This function is $(L,M)$-smooth and is minimized at $x$, because $0\in\partial\phi(x)$. Using its upper model at $y$ and minimizing in the direction $-(g_y-g_x)$ gives
\begin{align*}
\phi(x)
&\leq\inf_{r\geq0}\left\{\phi(y)-ra+Mr+\frac L2r^2\right\}\\
&=\phi(y)-\frac{(a-M)^2}{2L}.
\end{align*}
Equivalently,
\[
f(x)-\langle g_x,x\rangle
\leq f(y)-\langle g_x,y\rangle-\frac{(a-M)^2}{2L}.
\]
Adding the same inequality with $(x,g_x)$ and $(y,g_y)$ interchanged yields
\begin{equation}\label{eq:nablaf2}
a^2\leq L\langle g_x-g_y,x-y\rangle-M^2+2Ma.
\end{equation}
Dividing by $a>0$, applying Cauchy--Schwarz, and dropping the negative term gives
$a\leq L\|x-y\|+2M$. Substitution into \eqref{eq:nablaf2} proves
\[
a^2-L\langle g_x-g_y,x-y\rangle
\leq-M^2+2M(L\|x-y\|+2M)
=3M^2+2LM\|x-y\|.
\]
\end{proof}

\noindent For the remainder of this appendix, the assumptions of \Cref{thm:hp_reproducibility_corrected} prevail. Define the deterministic constrained trajectory by
\begin{equation}\label{eq:exact_constrained_trajectory}
y_1=x_1,\qquad
 y_{k+1}=\arg\min_{y\in\cK}
 \left\{\langle\nabla f(y_k),y\rangle+\frac1{\gamma_k}D_\psi(y,y_k)\right\}.
\end{equation}
For $0\leq n\leq K$, let
\begin{align*}
M_n&=\sum_{k=1}^n\gamma_k^2\|\xi_k\|^2,\qquad V_n=\sum_{k=1}^n\gamma_k^2\sigma_k^2,\\
G_n&=-\sum_{k=1}^n\gamma_k\left\langle\xi_k,
\nabla\psi(x_k)-\nabla\psi(y_k)-\gamma_k(\nabla f(x_k)-\nabla f(y_k))\right\rangle.
\end{align*}
Empty sums are zero. These specialize to the quantities in \Cref{sec: Main Theorem} when $\psi=\frac12\|\cdot\|^2$. We use $M'_n,G'_n$ for the corresponding quantities with $x_k,\xi_k$ replaced by $x'_k,\xi'_k$.

\begin{lemma}[Error decomposition]\label{lem:pathwise_stability_exact_trajectory_appendix}
\noindent It holds that
\begin{align*}
\sup_{1\leq i\leq K+1}\|\nabla\psi(x_i)-\nabla\psi(y_i)\|^2
&\leq\frac{36}{5}M^2\sum_{k=1}^K\gamma_k^2
+\frac{48}{5}L^2M^2\left(\sum_{k=1}^K\gamma_k^2\right)^2\\
&\quad+14\left(\sum_{k=1}^K\gamma_k\beta_k\right)^2
+4M_K+4\sup_{1\leq j\leq K}(G_j)_+.
\end{align*}
\end{lemma}
\begin{proof}
\noindent By first-order optimality, there exist
$n_{k+1}\in N_{\cK}(x_{k+1})$ and $m_{k+1}\in N_{\cK}(y_{k+1})$ such that
\begin{align*}
\nabla\psi(x_{k+1})+\gamma_kn_{k+1}
&=\nabla\psi(x_k)-\gamma_k\nabla f(x_k)-\gamma_kb_k-\gamma_k\xi_k,\\
\nabla\psi(y_{k+1})+\gamma_km_{k+1}
&=\nabla\psi(y_k)-\gamma_k\nabla f(y_k).
\end{align*}
Subtracting these identities and using \Cref{ass:constraint_compatibility}, we obtain
\begin{align*}
&\|\nabla\psi(x_{k+1})-\nabla\psi(y_{k+1})\|^2\\
&\leq\|\nabla\psi(x_{k+1})-\nabla\psi(y_{k+1})+\gamma_k(n_{k+1}-m_{k+1})\|^2\\
&=\big\|\nabla\psi(x_k)-\nabla\psi(y_k)
-\gamma_k(\nabla f(x_k)-\nabla f(y_k))-\gamma_kb_k-\gamma_k\xi_k\big\|^2.
\end{align*}
The first inequality follows by expanding the square: the cross term is nonnegative by constraint compatibility.
Therefore, using $\|b_k\|\leq\beta_k$ and $\|a+b\|^2\leq2\|a\|^2+2\|b\|^2$ only on the last quadratic term,
\begin{align*}
\|\nabla\psi(x_{k+1})-\nabla\psi(y_{k+1})\|^2
&\leq\left\|\nabla\psi(x_k)-\nabla\psi(y_k)-\gamma_k(\nabla f(x_k)-\nabla f(y_k))\right\|^2\\
&\quad-2\gamma_k\left\langle\xi_k,\nabla\psi(x_k)-\nabla\psi(y_k)-\gamma_k(\nabla f(x_k)-\nabla f(y_k))\right\rangle\\
&\quad+2\gamma_k\beta_k\left\|\nabla\psi(x_k)-\nabla\psi(y_k)-\gamma_k(\nabla f(x_k)-\nabla f(y_k))\right\|\\
&\quad+2\gamma_k^2\beta_k^2+2\gamma_k^2\|\xi_k\|^2.
\end{align*}
Moreover,
\begin{align*}
&\left\|\nabla\psi(x_k)-\nabla\psi(y_k)-\gamma_k(\nabla f(x_k)-\nabla f(y_k))\right\|^2\\
&=\|\nabla\psi(x_k)-\nabla\psi(y_k)\|^2
+\gamma_k^2\|\nabla f(x_k)-\nabla f(y_k)\|^2\\
&\quad-2\gamma_k\left\langle\nabla f(x_k)-\nabla f(y_k),\nabla\psi(x_k)-\nabla\psi(y_k)\right\rangle.
\end{align*}
By \Cref{ass:mirror_compatibility},
\[
\left\langle\nabla f(x_k)-\nabla f(y_k),\nabla\psi(x_k)-\nabla\psi(y_k)\right\rangle
\geq\left\langle\nabla f(x_k)-\nabla f(y_k),x_k-y_k\right\rangle.
\]
The latter inner product is nonnegative. Since $2/\gamma_k\geq L$ (also when $L=0$),
\begin{align*}
&\gamma_k^2\|\nabla f(x_k)-\nabla f(y_k)\|^2
-2\gamma_k\left\langle\nabla f(x_k)-\nabla f(y_k),x_k-y_k\right\rangle\\
&\leq\gamma_k^2\left(\|\nabla f(x_k)-\nabla f(y_k)\|^2
-L\left\langle\nabla f(x_k)-\nabla f(y_k),x_k-y_k\right\rangle\right)\\
&\leq\gamma_k^2\left(3M^2+2LM\|x_k-y_k\|\right),
\end{align*}
where the last step uses \Cref{lem:LM_smooth}. Strong convexity gives
$\|x_k-y_k\|\leq\|\nabla\psi(x_k)-\nabla\psi(y_k)\|$, and hence
\begin{align}
\label{eq:pathwise_one_step_deterministic_part}
&\left\|\nabla\psi(x_k)-\nabla\psi(y_k)-\gamma_k(\nabla f(x_k)-\nabla f(y_k))\right\|^2\nonumber\\
&\leq\|\nabla\psi(x_k)-\nabla\psi(y_k)\|^2
+\gamma_k^2\left(3M^2+2LM\|\nabla\psi(x_k)-\nabla\psi(y_k)\|\right).
\end{align}
Combining these inequalities, summing from $k=1$ to $j$, and using $x_1=y_1$, gives, for every $j\leq K$,
\begin{align*}
\|\nabla\psi(x_{j+1})-\nabla\psi(y_{j+1})\|^2
&\leq\sum_{k=1}^j\gamma_k^2\left(3M^2+2LM\|\nabla\psi(x_k)-\nabla\psi(y_k)\|\right)+2G_j\\
&\quad+2\sum_{k=1}^j\gamma_k\beta_k
\left\|\nabla\psi(x_k)-\nabla\psi(y_k)-\gamma_k(\nabla f(x_k)-\nabla f(y_k))\right\|\\
&\quad+2\sum_{k=1}^j\gamma_k^2\beta_k^2+2\sum_{k=1}^j\gamma_k^2\|\xi_k\|^2.
\end{align*}
First, Young's inequality gives
\begin{align*}
&\sum_{k=1}^j\gamma_k^2\left(3M^2+2LM\|\nabla\psi(x_k)-\nabla\psi(y_k)\|\right)\\
&\leq\frac14\sup_{1\leq i\leq K+1}\|\nabla\psi(x_i)-\nabla\psi(y_i)\|^2
+3M^2\sum_{k=1}^K\gamma_k^2
+4L^2M^2\left(\sum_{k=1}^K\gamma_k^2\right)^2.
\end{align*}
Second, \eqref{eq:pathwise_one_step_deterministic_part} implies, for every $k\leq K$,
\begin{align}
\label{eq:uniform_deterministic_part}
&\left\|\nabla\psi(x_k)-\nabla\psi(y_k)-\gamma_k(\nabla f(x_k)-\nabla f(y_k))\right\|^2\nonumber\\
&\leq\frac54\sup_{1\leq i\leq K+1}\|\nabla\psi(x_i)-\nabla\psi(y_i)\|^2
+3M^2\sum_{i=1}^K\gamma_i^2
+4L^2M^2\left(\sum_{i=1}^K\gamma_i^2\right)^2.
\end{align}
Applying $2ab\leq a^2/5+5b^2$ to the corresponding square root gives
\begin{align*}
&2\sum_{k=1}^j\gamma_k\beta_k
\left\|\nabla\psi(x_k)-\nabla\psi(y_k)-\gamma_k(\nabla f(x_k)-\nabla f(y_k))\right\|\\
&\leq\frac14\sup_{1\leq i\leq K+1}\|\nabla\psi(x_i)-\nabla\psi(y_i)\|^2
+\frac35M^2\sum_{k=1}^K\gamma_k^2\\
&\quad+\frac45L^2M^2\left(\sum_{k=1}^K\gamma_k^2\right)^2
+5\left(\sum_{k=1}^K\gamma_k\beta_k\right)^2.
\end{align*}
Also,
\[
2\sum_{k=1}^j\gamma_k^2\beta_k^2\leq2\left(\sum_{k=1}^K\gamma_k\beta_k\right)^2,
\qquad
2\sum_{k=1}^j\gamma_k^2\|\xi_k\|^2\leq2M_K.
\]
Taking the supremum over $j\leq K$ therefore yields
\begin{align*}
\sup_{1\leq i\leq K+1}\|\nabla\psi(x_i)-\nabla\psi(y_i)\|^2
&\leq\frac12\sup_{1\leq i\leq K+1}\|\nabla\psi(x_i)-\nabla\psi(y_i)\|^2
+\frac{18}{5}M^2\sum_{k=1}^K\gamma_k^2\\
&\quad+\frac{24}{5}L^2M^2\left(\sum_{k=1}^K\gamma_k^2\right)^2
+7\left(\sum_{k=1}^K\gamma_k\beta_k\right)^2\\
&\quad+2M_K+2\sup_{1\leq j\leq K}(G_j)_+.
\end{align*}
Absorbing the first term on the right proves the claim.
\end{proof}

\begin{lemma}[Quadratic noise term]\label{lem:quadratic_noise_term_appendix}
\noindent For every $\delta\in(0,1)$,
\[
\mathbb P\left(M_K\leq V_K\log\frac2\delta\right)\geq1-\delta.
\]
The same bound holds for $M'_K$.
\end{lemma}
\begin{proof}
\noindent If $V_K=0$, all $\xi_k$ vanish almost surely and the result is immediate. Otherwise, omit the indices with $\sigma_k=0$ and set
$\theta_k=\gamma_k^2\sigma_k^2/V_K$. These deterministic weights are nonnegative and sum to one, and
\[
\frac{M_K}{V_K}=\sum_{k:\sigma_k>0}\theta_k\frac{\|\xi_k\|^2}{\sigma_k^2}.
\]
By conditional Jensen's inequality,
\[
\E_{k-1}\exp\left(\theta_k\frac{\|\xi_k\|^2}{\sigma_k^2}\right)
\leq\left(\E_{k-1}\exp\left(\frac{\|\xi_k\|^2}{\sigma_k^2}\right)\right)^{\theta_k}
\leq2^{\theta_k}.
\]
Iterating conditional expectations backwards gives
$\E\exp(M_K/V_K)\leq2$. Markov's inequality then yields
\[
\mathbb P\left(M_K>V_K\log\frac2\delta\right)
\leq2\exp\left(-\log\frac2\delta\right)=\delta.
\]
The proof for $M'_K$ is identical.
\end{proof}

\noindent To bound the other stochastic term, we use Ville's inequality \citep{Ville1939,Howard2020} and a scalar exponential-moment estimate.
\begin{lemma}[Ville's inequality]\label{lem:ville}
\noindent Let $(Z_j)_{j=0}^K$ be a nonnegative supermartingale with $Z_0\leq1$. For every $\delta\in(0,1)$,
\[
\mathbb P\left(\sup_{0\leq j\leq K}Z_j\geq\frac1\delta\right)\leq\delta.
\]
\end{lemma}

\begin{lemma}[Scalarization of the noise]\label{lem:scalarization_noise}
\noindent Suppose \Cref{ass:biased_subgaussian_oracle} holds. For every $\mathcal F_{k-1}$-measurable $\cH$-valued random vector $u$ and every $\lambda\in\R$, almost surely,
\[
\E_{k-1}\exp(\lambda\langle\xi_k,u\rangle)
\leq\exp\left((2\log2)\lambda^2\sigma_k^2\|u\|^2\right).
\]
\end{lemma}
\begin{proof}
\noindent Condition on $\mathcal F_{k-1}$ and set $Y=\langle\xi_k,u\rangle$ and $s=\sigma_k\|u\|$. If $s=0$, then $Y=0$ and the claim is immediate. Otherwise, under this conditional law,
\[
\E Y=0,\qquad \E\exp(Y^2/s^2)\leq2.
\]
Let $a=\lambda^2s^2$. If $a\leq1$, let $Y'$ be an independent copy under the conditional law. Jensen's inequality and symmetry give
\begin{align*}
\E e^{\lambda Y}
&\leq\E e^{\lambda(Y-Y')}
=\E\cosh(\lambda(Y-Y'))\\
&\leq\E\exp\left(\frac{\lambda^2(Y-Y')^2}{2}\right)
\leq\left(\E e^{\lambda^2Y^2}\right)^2.
\end{align*}
Since $a\leq1$,
\[
\E e^{\lambda^2Y^2}
=\E\left(e^{Y^2/s^2}\right)^a
\leq\left(\E e^{Y^2/s^2}\right)^a\leq2^a.
\]
Consequently, $\E e^{\lambda Y}\leq\exp(2\log(2)\lambda^2s^2)$.
If $a\geq1$, Young's inequality gives
\[
|\lambda Y|\leq\frac{Y^2}{2s^2}+\frac a2,
\qquad
\E e^{\lambda Y}\leq e^{a/2}2^{1/2}\leq\exp(2\log(2)a),
\]
where the last inequality uses $a\geq1$. Substituting $s=\sigma_k\|u\|$ proves the claim. The auxiliary independent copy can be constructed on a product extension of the conditional law.
\end{proof}

\begin{lemma}[Maximal term]\label{lem:martingale_term_appendix}
\noindent For every $\delta\in(0,1)$, with probability at least $1-\delta$,
\begin{align*}
\sup_{1\leq j\leq K}(G_j)_+
&\leq\frac1{16}\sup_{1\leq i\leq K+1}\|\nabla\psi(x_i)-\nabla\psi(y_i)\|^2
+\frac3{20}M^2\sum_{k=1}^K\gamma_k^2\\
&\quad+\frac15L^2M^2\left(\sum_{k=1}^K\gamma_k^2\right)^2
+40\log(2)V_K\log\frac1\delta.
\end{align*}
The same bound holds for $G'_j$ with the primed iterates in the supremum.
\end{lemma}
\begin{proof}
\noindent If $V_K=0$, then $G_j=0$ almost surely for all $j$, so assume $V_K>0$.
For $\lambda>0$ and $j=0,\ldots,K$, define
\begin{align*}
Z_j=\exp\Bigg(&\lambda G_j-2\log(2)\lambda^2\sum_{k=1}^j\gamma_k^2\sigma_k^2\\
&\qquad\times\left\|\nabla\psi(x_k)-\nabla\psi(y_k)-\gamma_k(\nabla f(x_k)-\nabla f(y_k))\right\|^2\Bigg).
\end{align*}
Here $Z_0=1$. The vector
$\nabla\psi(x_k)-\nabla\psi(y_k)-\gamma_k(\nabla f(x_k)-\nabla f(y_k))$
is $\mathcal F_{k-1}$-measurable. Applying \Cref{lem:scalarization_noise} with the scalar parameter $-\lambda\gamma_k$ gives
\begin{align*}
&\E_{k-1}\exp\left(-\lambda\gamma_k\left\langle\xi_k,
\nabla\psi(x_k)-\nabla\psi(y_k)-\gamma_k(\nabla f(x_k)-\nabla f(y_k))\right\rangle\right)\\
&\leq\exp\left(2\log(2)\lambda^2\gamma_k^2\sigma_k^2
\left\|\nabla\psi(x_k)-\nabla\psi(y_k)-\gamma_k(\nabla f(x_k)-\nabla f(y_k))\right\|^2\right).
\end{align*}
Thus $\E_{j-1}Z_j\leq Z_{j-1}$, and $(Z_j)$ is a nonnegative supermartingale.
By \Cref{lem:ville}, with probability at least $1-\delta$, simultaneously for $j\leq K$,
\begin{align*}
G_j
&\leq2\log(2)\lambda\sum_{k=1}^j\gamma_k^2\sigma_k^2
\left\|\nabla\psi(x_k)-\nabla\psi(y_k)-\gamma_k(\nabla f(x_k)-\nabla f(y_k))\right\|^2
+\frac{\log(1/\delta)}{\lambda}\\
&\leq2\log(2)\lambda\sum_{k=1}^K\gamma_k^2\sigma_k^2
\left\|\nabla\psi(x_k)-\nabla\psi(y_k)-\gamma_k(\nabla f(x_k)-\nabla f(y_k))\right\|^2
+\frac{\log(1/\delta)}{\lambda}.
\end{align*}
The right-hand side is nonnegative and independent of $j$, so it also bounds $\sup_j(G_j)_+$. Using \eqref{eq:uniform_deterministic_part}, we obtain
\begin{align*}
\sup_{1\leq j\leq K}(G_j)_+
&\leq2\log(2)\lambda V_K\Bigg(
\frac54\sup_{1\leq i\leq K+1}\|\nabla\psi(x_i)-\nabla\psi(y_i)\|^2\\
&\hspace{3.1cm}+3M^2\sum_{k=1}^K\gamma_k^2
+4L^2M^2\left(\sum_{k=1}^K\gamma_k^2\right)^2\Bigg)
+\frac{\log(1/\delta)}{\lambda}.
\end{align*}
Choosing $\lambda=1/(40\log(2)V_K)$ gives $2\log(2)\lambda V_K=1/20$ and the claimed constants. The primed proof is identical.
\end{proof}

\begin{proof}{\Cref{thm:hp_reproducibility_corrected}}
\noindent Use the common deterministic constrained trajectory \eqref{eq:exact_constrained_trajectory}. Fix $\eta\in(0,1)$. The error decomposition gives
\begin{align*}
\sup_{1\leq i\leq K+1}\|\nabla\psi(x_i)-\nabla\psi(y_i)\|^2
&\leq\frac{36}{5}M^2\sum_{k=1}^K\gamma_k^2
+\frac{48}{5}L^2M^2\left(\sum_{k=1}^K\gamma_k^2\right)^2\\
&\quad+14\left(\sum_{k=1}^K\gamma_k\beta_k\right)^2
+4M_K+4\sup_{1\leq j\leq K}(G_j)_+.
\end{align*}
Apply \Cref{lem:quadratic_noise_term_appendix,lem:martingale_term_appendix}, each with failure probability $\eta/2$. With probability at least $1-\eta$, both
\[
M_K\leq V_K\log\frac4\eta
\]
and
\begin{align*}
\sup_{1\leq j\leq K}(G_j)_+
&\leq\frac1{16}\sup_{1\leq i\leq K+1}\|\nabla\psi(x_i)-\nabla\psi(y_i)\|^2
+\frac3{20}M^2\sum_{k=1}^K\gamma_k^2\\
&\quad+\frac15L^2M^2\left(\sum_{k=1}^K\gamma_k^2\right)^2
+40\log(2)V_K\log\frac2\eta
\end{align*}
hold. Substituting and using $\log(2/\eta)\leq\log(4/\eta)$ yields
\begin{align*}
\sup_{1\leq i\leq K+1}\|\nabla\psi(x_i)-\nabla\psi(y_i)\|^2
&\leq\frac14\sup_{1\leq i\leq K+1}\|\nabla\psi(x_i)-\nabla\psi(y_i)\|^2
+\frac{39}{5}M^2\sum_{k=1}^K\gamma_k^2\\
&\quad+\frac{52}{5}L^2M^2\left(\sum_{k=1}^K\gamma_k^2\right)^2
+14\left(\sum_{k=1}^K\gamma_k\beta_k\right)^2\\
&\quad+(4+160\log2)V_K\log\frac4\eta.
\end{align*}
Absorbing the first term on the right gives
\begin{align}
\label{eq:one_run_hp_bound}
\sup_{1\leq i\leq K+1}\|\nabla\psi(x_i)-\nabla\psi(y_i)\|^2
&\leq\frac{52}{5}M^2\sum_{k=1}^K\gamma_k^2
+\frac{208}{15}L^2M^2\left(\sum_{k=1}^K\gamma_k^2\right)^2\nonumber\\
&\quad+\frac{56}{3}\left(\sum_{k=1}^K\gamma_k\beta_k\right)^2
+\left(\frac{16}{3}+\frac{640}{3}\log2\right)V_K\log\frac4\eta.
\end{align}
The identical bound holds for the second run, with the same deterministic trajectory. Taking $\eta=\delta/2$ and applying a union bound, both bounds hold with probability at least $1-\delta$ and $\log(4/\eta)=\log(8/\delta)$.
For every $i\leq K+1$, \eqref{eq: divergence_dual} gives
\begin{align*}
\overline D_\psi(x_i,x'_i)
&\leq\|\nabla\psi(x_i)-\nabla\psi(x'_i)\|^2\\
&\leq2\|\nabla\psi(x_i)-\nabla\psi(y_i)\|^2
+2\|\nabla\psi(x'_i)-\nabla\psi(y_i)\|^2.
\end{align*}
Multiplying the one-run bound by four proves the stated bound, simultaneously for $i=1,\ldots,K+1$.
Finally, if $\overline D_\psi$ is jointly convex, then for every probability vector $q$,
\[
\overline D_\psi\left(\sum_{i=1}^{K+1}q_ix_i,\sum_{i=1}^{K+1}q_ix'_i\right)
\leq\sum_{i=1}^{K+1}q_i\overline D_\psi(x_i,x'_i),
\]
which is bounded by the same quantity on this event. This proves the claim.
\end{proof}

\section{Conditions Ensuring Compatibility}\label{sec:proof_of_conditions_for_mirror_compatibility}

\noindent We give sufficient conditions for the two compatibility assumptions used in \Cref{sec:mirror_extension}. We begin with separability.

\begin{definition}[Separability of a function]\label{def:sep}
\noindent Let $V\subseteq\cH$ and let $b=(e_i)_{i\in I}$ be an orthonormal basis, with $I$ finite or countable. A function $f\colon V\to\R$ is separable in $b$ if there are functions
$f_i\colon\{\langle x,e_i\rangle:x\in V\}\to\R$ such that
\[
f(x)=\sum_{i\in I}f_i(\langle x,e_i\rangle),\qquad x\in V.
\]
When $I$ is infinite, the series is required to converge in the chosen enumeration.
\end{definition}

\noindent We first record basic facts about separable functions and their derivatives. Sums below are finite if the orthonormal basis is finite.
\begin{lemma}[Separable subdifferentials]\label{lem:subdifferential_separable}
\noindent Let $f\colon\cH\to\R$ be convex, lower semicontinuous, and separable in an orthonormal basis $(e_i)_{i\in I}$. Then
\[
\partial f(x)=\left\{\sum_{i\in I}z_ie_i:
 z_i\in\partial f_i(\langle x,e_i\rangle),\ \sum_{i\in I}|z_i|^2<\infty\right\}.
\]
If $\psi\colon U\to\R$ is differentiable and separable in this basis, with $U$ open, then
\[
\nabla\psi(x)=\sum_{i\in I}\psi_i'(\langle x,e_i\rangle)e_i,\qquad x\in U.
\]
\end{lemma}
\begin{proof}
\noindent If $(z_i)$ belongs to the displayed set, sum the component subgradient inequalities and pass to the limit. The function series converge by separability and the inner-product series converges by Cauchy--Schwarz. This proves $\sum_i z_ie_i\in\partial f(x)$.
Conversely, for $z\in\partial f(x)$, fix $i$ and test the subgradient inequality at
$y=x+(t-\langle x,e_i\rangle)e_i$, $t\in\R$. The other components cancel, giving
\[
f_i(t)\geq f_i(\langle x,e_i\rangle)+\langle z,e_i\rangle(t-\langle x,e_i\rangle).
\]
Thus $\langle z,e_i\rangle\in\partial f_i(\langle x,e_i\rangle)$, and square summability follows from $z\in\cH$.
For the second statement, $U$ is open, so for every sufficiently small $t$,
\[
\frac{\psi(x+te_i)-\psi(x)}t
=\frac{\psi_i(\langle x,e_i\rangle+t)-\psi_i(\langle x,e_i\rangle)}t.
\]
Taking $t\to0$ identifies the derivative as $\langle\nabla\psi(x),e_i\rangle$. Expansion in the orthonormal basis proves the formula.
\end{proof}

\begin{definition}[Local convexity]
\noindent A function $h\colon J\to\R$ on an interval $J$ is locally convex if each point of $J$ has a relative neighborhood on which $h$ is convex.
\end{definition}
\begin{lemma}\label{lem: local_convex}
\noindent Every continuous locally convex function on an interval is convex.
\end{lemma}
\begin{proof}
\noindent Suppose otherwise. There are $a<b$ in the interval and a point between them at which the graph lies strictly above the chord joining $(a,h(a))$ and $(b,h(b))$. Subtract this affine chord and call the resulting function $g$. Then $g(a)=g(b)=0$, and the maximum $m$ of $g$ on $[a,b]$ is positive. Let $c$ be the leftmost maximizer. Continuity implies $c\in(a,b)$. By local convexity, for all sufficiently small $t>0$,
\[
m=g(c)\leq\frac12(g(c-t)+g(c+t))\leq m.
\]
Consequently $g(c-t)=m$, contradicting the choice of $c$.
\end{proof}

\begin{lemma}\label{lem:comp_preserve_conv}
\noindent Let $V\subseteq\cH$ be open and convex, and let $h\colon V\to\R$ be continuous and separable in an orthonormal basis $(e_i)_{i\in I}$. If $h$ is $\mu$-strongly convex, then every component $h_i$ is $\mu$-strongly convex on
$J_i=\{\langle x,e_i\rangle:x\in V\}$.
\end{lemma}
\begin{proof}
\noindent Fix $i$ and $x\in V$. On a sufficiently small interval around zero, the function $t\mapsto h(x+te_i)$ is $\mu$-strongly convex and differs from $t\mapsto h_i(\langle x,e_i\rangle+t)$ by a constant. Thus $h_i$ is locally $\mu$-strongly convex and continuous on $J_i$. Equivalently, $t\mapsto h_i(t)-\mu t^2/2$ is continuous and locally convex. Since $J_i$ is an interval, \Cref{lem: local_convex} implies convexity on all of $J_i$, proving the claim.
\end{proof}

\begin{lemma}\label{lem:dual_bound}\label{lem:dual_bound_appendix}
\noindent Let $f\colon\cH\to\R$ be convex and let $\psi\colon U\to\R$ be differentiable and $1$-strongly convex. Suppose that one of the following holds.
\begin{enumerate}
\item \noindent $\psi=c\|\cdot\|^2$ for some $c\geq\frac12$.\label{ass:psi_square_func}
\item \noindent $f$ and $\psi$ are separable in the same orthonormal basis.\label{ass:seperable}
\item \noindent $f(x)=\frac12\langle Hx,x\rangle$ and $\psi(x)=\langle(I+\epsilon B)x,x\rangle$, where $H,B$ are bounded self-adjoint operators, $H\succeq hI$ for some $h>0$, and
\[
0<\epsilon\leq\min\left\{\frac{h}{\|HB+BH\|_{\mathrm{op}}},\frac{1}{2\|B\|_{\mathrm{op}}}\right\}.
\]
A quotient with zero denominator in this display is interpreted as $+\infty$.
\end{enumerate}
\noindent Then \Cref{ass:mirror_compatibility} holds.
\end{lemma}
\begin{proof}
\noindent For $\psi=c\|\cdot\|^2$ with $c\geq1/2$, the desired inequality follows from
$\nabla\psi(x)-\nabla\psi(y)=2c(x-y)$ and monotonicity of $\partial f$.

\noindent Now suppose $f$ and $\psi$ are separable in the same basis. Write
$x_i=\langle x,e_i\rangle$, $y_i=\langle y,e_i\rangle$,
$g_i=\langle\nabla f(x),e_i\rangle$, and $h_i=\langle\nabla f(y),e_i\rangle$.
By \Cref{lem:subdifferential_separable},
$g_i\in\partial f_i(x_i)$ and $h_i\in\partial f_i(y_i)$.
The component functions $f_i$ are convex and the $\psi_i$ are $1$-strongly convex by \Cref{lem:comp_preserve_conv}. If $x_i\neq y_i$, then
\[
(g_i-h_i)(x_i-y_i)\geq0,\qquad
\frac{\psi_i'(x_i)-\psi_i'(y_i)}{x_i-y_i}\geq1.
\]
Multiplying gives
\[
(g_i-h_i)(\psi_i'(x_i)-\psi_i'(y_i))
\geq(g_i-h_i)(x_i-y_i).
\]
When $x_i=y_i$, both sides are zero, even if the selected subgradients differ. Summing over the basis, with convergence justified by Cauchy--Schwarz, proves
\[
\langle\nabla f(x)-\nabla f(y),\nabla\psi(x)-\nabla\psi(y)\rangle
\geq\langle\nabla f(x)-\nabla f(y),x-y\rangle.
\]

\noindent Finally, in the quadratic case,
$\nabla f(x)=Hx$ and $\nabla\psi(x)=2(I+\epsilon B)x$.
For $s=x-y$, the difference between the two sides of the compatibility inequality is
\[
\langle(H+\epsilon(HB+BH))s,s\rangle
\geq\big(h-\epsilon\|HB+BH\|_{\mathrm{op}}\big)\|s\|^2\geq0.
\]
Also,
\[
2(I+\epsilon B)\succeq2(1-\epsilon\|B\|_{\mathrm{op}})I\succeq I,
\]
so the specified $\psi$ is $1$-strongly convex. This completes the proof.
\end{proof}
\begin{remark}
\noindent In finite dimensions, symmetric matrices $H$ and $B$ have a common orthonormal eigenbasis if and only if they commute. Consequently, the quadratic criterion can cover pairs not obtained by simultaneous separability. Constraint compatibility must still be checked separately.
\end{remark}

\begin{lemma}[Compatible constraint sets]\label{lem:constraint_examples}
\noindent \Cref{ass:constraint_compatibility} holds in either of the following cases:
\begin{enumerate}
\item \noindent $\psi=c\|\cdot\|^2$, $c\geq1/2$, and $\cK$ is any nonempty closed convex subset of $U$;
\item \noindent $\cH=\R^d$, $\psi$ is separable in an orthonormal basis, and $\cK\subseteq U$ is a product of closed intervals in that basis.
\end{enumerate}
\end{lemma}
\begin{proof}
\noindent For $n\in N_{\cK}(x)$ and $m\in N_{\cK}(y)$, the defining inequalities imply
$\langle n-m,x-y\rangle\geq0$. This proves the first case.
In the second case, write $\cK=\prod_{i=1}^dJ_i$ in the indicated coordinates. Its normal cone is the product of the normal cones of the intervals. Thus
$(n_i-m_i)(x_i-y_i)\geq0$ for each $i$.
If $x_i\neq y_i$, $1$-strong convexity of $\psi_i$ gives
$(\psi_i'(x_i)-\psi_i'(y_i))/(x_i-y_i)\geq1$, so
\[
(n_i-m_i)(\psi_i'(x_i)-\psi_i'(y_i))\geq0.
\]
If $x_i=y_i$, the same product is zero. Summation proves the claim.
\end{proof}

\paragraph{Examples of separable objectives.} \noindent The separability condition on $f$ holds for several familiar objectives. Let $\phi\colon\mathcal Z\to\cH$ be measurable and suppose $(Z,Y)\sim\mu$ satisfies
$\E\|\phi(Z)\|^2<\infty$ and $\E[Y^2]<\infty$. Then
\[
f(x)=\E\big[(\langle x,\phi(Z)\rangle-Y)^2\big]
\]
is finite and separable in an orthonormal eigenbasis of the positive trace-class operator $\Sigma=\E[\phi(Z)\otimes\phi(Z)]$, including a basis of its kernel. Indeed, its quadratic part is diagonal in that basis and its linear part is $-2\langle\E[Y\phi(Z)],x\rangle$. This includes RKHS objectives \citep{Steinwart2008}. Applying the theorem still requires a compatible mirror map and feasible set, and optimization guarantees require an attained constrained minimum. Another class is given by additive objectives $f(x)=\sum_{i=1}^d f_i(x_i)$ \citep{Stone1985}.

\section{Experiments}\label{sec:experiments_appendix}
\noindent As mentioned in the \Cref{sec: examples}, \Cref{cor:clipping,cor:SsGM_last_iterate_rep_learner} indicate a tradeoff between low optimization error and high reproducibility in the sense that choosing a smaller step size schedule affects the query complexity so that the dependence on the reproducibility parameter improves but the dependence on the optimization error parameter worsens, while choosing larger step sizes has the opposite effect.
\Cref{prp:impossible_opt} further suggests that such a tradeoff is indeed inherent to the problem and not merely an artifact of our analysis. To further support this claim, in this section we present small scale experiments which demonstrate the tradeoff between performance and reproducibility can indeed be observed when using SsGM in practice. We would like to emphasize that these experiments are by no means exhaustive, and much more work would be needed to draw conclusions about the rate of the tradeoff. The purpose of the experiments in this work is merely to demonstrate the existence of this tradeoff. The results of the experiments can be found in \Cref{fig:experiments}.

\noindent Since the experiments do not measure runtime or other computational resources, the specific hardware used for the experiments are not relevant for the results. However, for the sake of transparency we mention that these experiments were run on a laptop with a 13th Gen Intel(R) Core(TM) i5-1345U CPU and 16GB of RAM.

\subsection{Description of Experiments}\label{sec:experiments_description}
\noindent All the experiments are conducted in the following way. Fix a step size $\gamma$ and pick $x_1, x_1'$ as the same random initial iterate. Then, for both of these, we do $K = 1000$ independent iterations of SsGM to compute the last iterates $x_{K+1}, x_{K+1}'$ using step size $\gamma$. We can then compute the average optimization error $\Delta = \frac{1}{2}(\Delta(x_{K+1}) + \Delta(x_{K+1}'))$ and the deviation $D = \|x_{K+1} - x_{K+1}'\|_2^2$. Now, repeat this procedure $1000$ times and get optimization errors $\Delta_1, \dots, \Delta_{1000}$ and deviations $D_1, \dots, D_{1000}$. This amounts to one point in the plots, where the x-coordinate is the average optimization error across all $1000$ repetitions, and the y-coordinate is the $90$th percentile among the 1000 deviations. Repeating this experiment for different step sizes then gives us a picture showing the tradeoff between getting small optimization error and small deviation.

\paragraph{$\ell_1$-norm experiment.}
\noindent In the first experiment we tested the function $f(x) = \|x\|_1$ for $x \in \R^d$ with $d=20$. This function therefore satisfies the constraints of \Cref{thm:hp_reproducibility_SsGM}, since $f$ is $\sqrt{d}$-Lipschitz. We used the gradient estimator $\ngrad f(x) = \sign(x) + \xi$ where $\sign$ is applied coordinate-wise and $\xi \sim N_d(0, 15I_d)$ is artificial Gaussian noise added to the gradient, and we chose the initial point as $x_1 = x_1' \sim N_d(0, 20I_d)$. We tested $30$ different step sizes where the first $15$ are equally spaced out in the interval $[0.001, 0.03)$ and the last $15$ are equally spaced out in the interval $[0.03, 0.15]$. This was to present step sizes both above and below the optimal step size w.r.t.\ optimization error.  The results of this experiment can be found in \Cref{fig:l1}.

\paragraph{$\ell_2$-norm experiment.}
\noindent This is very similar to the $\ell_1$-norm experiment except that we are testing the function $f(x) = \tfrac{1}{2}\|x\|_2^2$ for $x \in \R^{d}$ with $d=20$. This function therefore satisfies the constraints of \Cref{thm:hp_reproducibility_SsGM}, since $f$ is $1$-smooth. We used gradient estimator $\ngrad f(x) = x + \xi$ where $\xi \sim N_d(0, 5I_d)$, and we chose the initial point as $x_1 = x_1' \sim N_d(0, 20I_d)$. We again tested $30$ different step sizes with the first $15$ equally spaced out in the interval $[0.003, 0.006)$ and the remaining $15$ equally spaced out in $[0.006, 0.015]$. The results of this experiment can be found in \Cref{fig:l2}.
\begin{figure}
    \centering
    \subfloat[$f(x) = \|x\|_1$]{
        \label{fig:l1}%
        \experimentgraphic{Figures/l1_norm_experiment.png}%
    }%
    \subfloat[$f(x) = \tfrac{1}{2}\|x\|_2^2$]{%
        \label{fig:l2}%
        \experimentgraphic{Figures/l2_norm_experiment.png}%
    }%
    
    \subfloat[MNIST]{
        \label{fig:mnist}%
        \experimentgraphic{Figures/mnist_experiment.png}%
    }%
    \caption{Results from the experiments. For each step size we did 1000 repetitions of comparing two runs of SsGM and computed the average optimization error (x-coordinate) across all runs, and the 90th percentile of the deviations (y-coordinate) between the two runs. The color of each point represents what step size was used for these 1000 runs. We display both axes in logarithmic scale.}
    \label{fig:experiments}
\end{figure}
\paragraph{MNIST experiment.}
\noindent Finally, we did an experiment on the MNIST dataset. Here, we trained a linear classifier using logistic regression, so the loss function $f$ is the empirical log loss without regularization. To turn it into a binary classification problem, we changed the task to predicting whether the image is a zero or not. The dimension of MNIST is $d=784$. We chose the initial point as $x_1 = x_1' \sim N_d(0, I_d)$. To reduce runtime, we draw a random subset of $10{,}000$ images to run the experiment, and to estimate $f^\star = \inf_x f(x)$ we ran $3000$ iterations of full gradient descent on these images. We tested $20$ different step sizes with the first $10$ spaced out evenly on a log scale in the interval $[0.001, 0.2)$ and the remaining $10$ evenly spaced out on a log scale in $[0.2, 1]$. The results of this experiment can be found in \Cref{fig:mnist}.

\paragraph{Conclusions.}
\noindent All three experiments show a similar behavior. If the step size is too big, you improve both optimization error and the deviation by decreasing the step size. At some point, you will hit the optimal step size w.r.t.\ optimization error, and beyond this point the error starts to increase again, while the deviation continues to decrease. Thus, in this range of step size, there is a clear tradeoff between reproducibility and performance.

\section{Proofs of Impossibility Results}\label{app: impossible}

\begin{proof}{\Cref{prp:infinite_horizon}}
\noindent Take $f\equiv0$, $\cK=\R$, and an oracle returning independent $N(0,1)$ random variables at every call. It is unbiased and satisfies \Cref{ass:biased_subgaussian_oracle}, for example with $\sigma_k^2=8/3$.
For two runs started at zero,
\[
x_{K+1}-x'_{K+1}=\sum_{k=1}^K\gamma_k(U'_k-U_k)
\sim N\left(0,2\sum_{k=1}^K\gamma_k^2\right).
\]
If $\sum_{k\geq1}\gamma_k^2\geq v>0$, then for all sufficiently large $K$ the partial sum is at least $v/2$. Thus
\[
\mathbb P\left(|x_{K+1}-x'_{K+1}|^2>\frac v4\right)
\geq2\bigl(1-\Phi(1/2)\bigr)>\frac35.
\]
\end{proof}

\begin{proof}{\Cref{prp:impossible_opt}}
\noindent Use the same function, domain, and oracle. With $\gamma_k=\gamma K^{-1/2}$ for $k\in[K]$, the sum of squared step sizes equals $\gamma^2$, so
\[
x_{K+1}-x'_{K+1}\sim N(0,2\gamma^2).
\]
Consequently,
\[
\mathbb P\left(|x_{K+1}-x'_{K+1}|^2>\frac{\gamma^2}{2}\right)
=2\bigl(1-\Phi(1/2)\bigr)>\frac35.
\]
\end{proof}

\section{Proofs of the Reproducible-Learnability Results}
\noindent We prove \Cref{cor:clipping} and give a shared proof of \Cref{cor:SsGM_last_iterate_rep_learner,cor:smd_last_iterate_rep_learner}. Each argument combines an optimization event and a reproducibility event, each with failure probability at most $\delta/2$.

\subsection{Clipped SsGM}\label{app: clip}

\begin{proof}{\Cref{lem: bias_clip}}
\noindent Write $P=P_\lambda$, $r=(\|\mu\|-\lambda)_+$, and $A=\{\|X\|\leq\lambda\}$. Nonexpansivity of $P$ and $\E[X-\mu]=0$ give
\begin{align*}
\|\E[PX]-\mu\|&\leq\|\E[PX-P\mu]\|+r,\\
\|\E[PX-P\mu]\|
&=\left\|\E[(X-\mu)\mathbf1_A]+(\mu-P\mu)\mathbb P(A)
+\E[(PX-P\mu)\mathbf1_{A^c}]\right\|\\
&\leq2\E[\|X-\mu\|\mathbf1_{A^c}]+r\\
&\leq2\sigma\mathbb P(A^c)^{1-1/p}+r.
\end{align*}
Also, by Markov's inequality,
\[
\mathbb P(A^c)\leq\frac{\E\|X\|^p}{\lambda^p}
\leq\frac{2^{p-1}(\sigma^p+\|\mu\|^p)}{\lambda^p}.
\]
Since $2\cdot2^{(p-1)^2/p}\leq4$ and $t\mapsto t^{(p-1)/p}$ is subadditive,
\begin{align*}
\|\E[PX]-\mu\|
&\leq4\lambda^{1-p}\sigma(\sigma^p+\|\mu\|^p)^{(p-1)/p}+2r\\
&\leq4\lambda^{1-p}(\sigma^p+\sigma\|\mu\|^{p-1})+2r\\
&\leq4\left(\lambda^{1-p}(\sigma^p+\sigma\|\mu\|^{p-1})+r\right).
\end{align*}
The same argument under a conditional law gives the conditional version used in the corollary.
\end{proof}

\noindent The following bound specializes the argument of \citet[Theorem~2]{Parletta2025} to constant step sizes and clipping levels. We give the details for the conditional oracle model, using enlarged constants and a lower bound of one for the auxiliary distance normalization.
\begin{theorem}[Optimization error of clipped SsGM]\label{thm: opt_error_clip}
\noindent Let $f$ be convex and $M$-Lipschitz on $\cH$, let $x_\star\in\arg\min_{\cK}f$, and suppose the raw estimates satisfy \eqref{eq:conditional_p_moment}. Run projected clipped SsGM with $\psi=\frac12\|\cdot\|^2$, constant $\gamma>0$, and constant $\lambda>0$ satisfying $\lambda\geq2M$. Let $\overline x_K=K^{-1}\sum_{i=1}^Kx_i$, $R\geq\max\{1,\|x_1-x_\star\|\}$, and set
\[
a_p=2^{p-1}\sigma^p,\qquad b_p=2^{p-1}(\sigma^p+M^p).
\]
For every $\delta\in(0,1)$, with probability at least $1-\delta$,
\begin{align*}
\Delta(\overline x_K)\leq\frac1{2K\gamma}\Bigg(&R+2a_pK\gamma\lambda^{1-p}+b_pK\gamma^2\lambda^{2-p}\\
&+\frac83(\gamma\lambda+\gamma^2\lambda^2)\log\frac2\delta\\
&+\sqrt{2b_pK}\left(2\gamma\lambda^{1-p/2}+\gamma^2\lambda^{2-p/2}\right)
\sqrt{\log\frac2\delta}\Bigg)^2.
\end{align*}
\end{theorem}
\begin{proof}
\noindent Write $u_i=P_\lambda\widetilde\nabla f_i(x_i)$ and $g_i=\nabla f(x_i)$. Since $\|g_i\|\leq M\leq\lambda/2$,
\begin{align*}
\|\E_{i-1}u_i-g_i\|
&\leq\E_{i-1}\big[(\|\widetilde\nabla f_i(x_i)\|-\lambda)_+\big]\\
&\leq\E_{i-1}\!\left[
\|\widetilde\nabla f_i(x_i)-g_i\|
\mathbf1_{\{\|\widetilde\nabla f_i(x_i)-g_i\|>\lambda/2\}}
\right]\\
&\leq a_p\lambda^{1-p}.
\end{align*}
Also, $\|P_\lambda z\|^2\leq\lambda^{2-p}\|z\|^p$, so
\begin{equation}\label{eq:clipped_conditional_second_moment}
\E_{i-1}\|u_i\|^2\leq b_p\lambda^{2-p},\qquad
\E_{i-1}\|u_i\|^4\leq b_p\lambda^{4-p}.
\end{equation}
Set $r_i=\|x_i-x_\star\|$ and $D_i=\max\{1,r_1,\ldots,r_i\}$. Define the martingale differences
\[
\zeta_i=\left\langle u_i-\E_{i-1}u_i,\frac{x_\star-x_i}{D_i}\right\rangle,
\qquad
\nu_i=\frac{\|u_i\|^2-\E_{i-1}\|u_i\|^2}{D_i}.
\]
They satisfy
\begin{align*}
|\zeta_i|&\leq2\lambda,&\E_{i-1}\zeta_i^2&\leq b_p\lambda^{2-p},\\
|\nu_i|&\leq\lambda^2,&\E_{i-1}\nu_i^2&\leq b_p\lambda^{4-p}.
\end{align*}
The maximal Bernstein--Freedman inequality, as used in \citet[Proposition~1]{Parletta2025}, gives an event of probability at least $1-\delta$ on which, simultaneously for $j\leq K$,
\begin{align*}
\gamma\sum_{i=1}^j\zeta_i
&\leq\frac43\gamma\lambda\log\frac2\delta
+\sqrt{2b_pK}\,\gamma\lambda^{1-p/2}\sqrt{\log\frac2\delta},\\
\gamma^2\sum_{i=1}^j\nu_i
&\leq\frac23\gamma^2\lambda^2\log\frac2\delta
+\sqrt{2b_pK}\,\gamma^2\lambda^{2-p/2}\sqrt{\log\frac2\delta}.
\end{align*}
Each bound is applied with failure probability $\delta/2$.

\noindent By nonexpansivity of projection and convexity of $f$,
\[
2\gamma\Delta(x_i)+r_{i+1}^2
\leq r_i^2+2\gamma\langle u_i-g_i,x_\star-x_i\rangle+\gamma^2\|u_i\|^2.
\]
Divide by $D_i$ and sum to $j$. Since $D_i$ is nondecreasing,
\[
\sum_{i=1}^j\frac{r_i^2-r_{i+1}^2}{D_i}
\leq\frac{r_1^2}{D_1}-\frac{r_{j+1}^2}{D_j}.
\]
Using $\Delta(x_i)\geq0$, $r_1^2/D_1\leq R$, and the conditional bounds above, we obtain
\begin{align*}
2\gamma\sum_{i=1}^j\Delta(x_i)+r_{j+1}^2
\leq D_j\Bigg(&R+2a_pK\gamma\lambda^{1-p}+b_pK\gamma^2\lambda^{2-p}\\
&+2\gamma\sum_{i=1}^j\zeta_i+\gamma^2\sum_{i=1}^j\nu_i\Bigg).
\end{align*}
Let $C$ denote the deterministic expression inside the large parentheses in the theorem's bound. On the event above, the right-hand side is at most $D_jC$, where we have enlarged the coefficient $2/3$ of $\gamma^2\lambda^2\log(2/\delta)$ to $8/3$. Moreover, $C\geq R\geq1$.
Writing $D=\max\{1,r_1,\ldots,r_{K+1}\}$, either $D\leq R\leq C$, or its maximum is attained at some $r_{j+1}>R$ and $D^2\leq D_jC\leq DC$. Thus $D\leq C$ in either case. Taking $j=K$ gives
\[
2K\gamma\Delta(\overline x_K)
\leq2\gamma\sum_{i=1}^K\Delta(x_i)
\leq D_KC\leq C^2,
\]
which proves the result.
\end{proof}

\begin{proof}{\Cref{cor:clipping}}
\noindent The interval for $\theta$ is nonempty because $\alpha>(p+1)/(2p)$. Throughout, take
$K\geq\max\{1,(2M)^{1/\theta}\}$, so $\lambda=K^\theta\geq2M$. The conditional version of \Cref{lem: bias_clip} gives
\[
\beta_k\leq4K^{-(p-1)\theta}(\sigma^p+\sigma M^{p-1}).
\]
The centered clipped estimate has norm at most $2K^\theta$, and hence satisfies \Cref{ass:biased_subgaussian_oracle} with squared parameter $4K^{2\theta}/\log2$.

\paragraph{Reproducibility.}
\noindent Since an $M$-Lipschitz convex function is $(0,2M)$-smooth, applying \Cref{thm:hp_reproducibility_SsGM} with failure probability $\delta/2$ and weights $q_1=\cdots=q_K=1/K$, $q_{K+1}=0$, gives
\begin{align}
\label{eq: clip1}
\|\overline x_K-\overline x'_K\|^2
&\leq\frac{832}{5}M^2K^{-(2\alpha-1)}\nonumber\\
&\quad+\frac4{\log2}\left(\frac{64}{3}+\frac{2560}{3}\log2\right)
\ell_\delta K^{-[2(\alpha-\theta)-1]}\nonumber\\
&\quad+\frac{3584}{3}(\sigma^p+\sigma M^{p-1})^2
K^{-[2\alpha+2(p-1)\theta-2]}.
\end{align}
All three decay exponents are positive. An explicit sufficient choice is to require each term in \eqref{eq: clip1} to be at most $\tau/3$, or equivalently to take $K$ at least the maximum of
\begin{align*}
&\left(\frac{2496M^2}{5\tau}\right)^{\frac1{2\alpha-1}},\\
&\left(\frac{12}{\log2}\left(\frac{64}{3}+\frac{2560}{3}\log2\right)
\frac{\ell_\delta}{\tau}\right)^{\frac1{2(\alpha-\theta)-1}},\\
&\left(\frac{3584(\sigma^p+\sigma M^{p-1})^2}{\tau}\right)^{\frac1{2\alpha+2(p-1)\theta-2}}.
\end{align*}
Up to constants depending only on the fixed exponents, these are the three terms in $\cC_1$.

\paragraph{Optimization error.}
\noindent Apply \Cref{thm: opt_error_clip} with failure probability $\delta/2$. Since $\log(4/\delta)\leq\ell_\delta$ and
$\gamma\lambda=K^{\theta-\alpha}\leq1$, the expression inside its square is at most
\begin{align*}
R&+2a_pK^{1-\alpha-(p-1)\theta}
+b_pK^{1-2\alpha+(2-p)\theta}\\
&+\frac{16}{3}\ell_\delta K^{-\alpha+\theta}
+3\sqrt{2b_p\ell_\delta}\,K^{1/2-\alpha+(1-p/2)\theta}.
\end{align*}
Using $(\sum_{i=1}^5t_i)^2\leq5\sum_{i=1}^5t_i^2$ and dividing by $2K\gamma$ yields
\begin{align}
\label{eq:clip2}
\Delta(\overline x_K)
&\leq\frac52R^2K^{-(1-\alpha)}
+10a_p^2K^{-[\alpha-1+2(p-1)\theta]}\nonumber\\
&\quad+\frac52b_p^2K^{-[3\alpha-1-2(2-p)\theta]}
+\frac{640}{9}\ell_\delta^2K^{-[1+\alpha-2\theta]}\nonumber\\
&\quad+45b_p\ell_\delta K^{-[\alpha-(2-p)\theta]}.
\end{align}
Every exponent is positive under the stated assumptions. To make this at most $\varepsilon$, it suffices to take $K$ at least the maximum of
\begin{align*}
&\left(\frac{25R^2}{2\varepsilon}\right)^{\frac1{1-\alpha}},
&&\left(\frac{50a_p^2}{\varepsilon}\right)^{\frac1{\alpha-1+2(p-1)\theta}},\\
&\left(\frac{25b_p^2}{2\varepsilon}\right)^{\frac1{3\alpha-1-2(2-p)\theta}},
&&\left(\frac{3200\ell_\delta^2}{9\varepsilon}\right)^{\frac1{1+\alpha-2\theta}},\\
&\left(\frac{225b_p\ell_\delta}{\varepsilon}\right)^{\frac1{\alpha-(2-p)\theta}}.
\end{align*}
These are the five terms in $\cC_2$ up to constants depending on $p,\alpha,\theta$. Taking the ceiling of the maximum of all the sufficient lower bounds on $K$ and using a union bound gives both guarantees with probability at least $1-\delta$, uniformly over the stated class.

\noindent For the simplified expression, the exponent $2\alpha-1$ in the first reproducibility term exceeds $2(\alpha-\theta)-1$. In \eqref{eq:clip2}, each exponent other than $1-\alpha$ strictly exceeds $1-\alpha$. For example,
$\alpha-1+2(p-1)\theta>1-\alpha$ by the lower bound on $\theta$, and the other comparisons follow from $\theta<\alpha-1/2$ and $1<p\leq2$. Thus the simplified rates in the remark follow.
\end{proof}

\subsection{Unbiased Last Iterates}\label{app:unbiased_SMD}\label{app:unbiased_SsGM}
\noindent We state the last-iterate optimization bound once for SMD; projected SsGM is its specialization to $\psi=\frac12\|\cdot\|^2$. The harmonic factor multiplies both the $M^2$ and noise terms.
\begin{theorem}[Last iterate of SMD]\label{thm:smd_last_iterate_optimization_error}
\noindent Let $f\in\cF_{(L,M)}$, let $\psi$ satisfy the standing assumptions, and let $x_\star\in\arg\min_{\cK}f$. Suppose the oracle satisfies \Cref{ass:biased_subgaussian_oracle} with $\beta_k=0$ and $\sigma_k=\sigma\geq0$. Run constrained SMD for $K\geq2$ iterations with a constant step size $\gamma>0$, with $\gamma\leq1/(2L)$ when $L>0$. Then, with probability at least $1-\delta$,
\begin{align*}
\Delta(x_{K+1})\leq4\Bigg(&\frac{LD_\psi(x_\star,x_1)}K
+\frac{D_\psi(x_\star,x_1)}{\gamma K}\\
&+\gamma\left[M^2+\sigma^2\left(1+2\log\frac2\delta\right)\right]\log(eK)\Bigg).
\end{align*}
Neither compatibility assumption is needed for this optimization bound.
\end{theorem}
\begin{proof}
\noindent For $\sigma>0$ and $0\leq t\leq\sigma^{-2}$, conditional Jensen's inequality gives
\[
\E_{k-1}\exp(t\|\xi_k\|^2)
\leq2^{t\sigma^2}\leq\exp(t\sigma^2).
\]
Thus our noise assumption implies Assumption~5B of \citet{Liu2024}, with the same parameter. Applying their Lemma~4.3, or the constant-step calculation in the proof of their Theorem~C.2, with no composite term and no strong convexity gives
\[
\Delta(x_{K+1})
\leq\frac{4D_\psi(x_\star,x_1)}{K\gamma}
+4\gamma\left[M^2+\sigma^2\left(1+2\log\frac2\delta\right)\right]
\sum_{j=1}^K\frac1j.
\]
Since $\sum_{j=1}^K1/j\leq1+\log K=\log(eK)$, adding the nonnegative term $4LD_\psi(x_\star,x_1)/K$ proves the stated form. The zero-noise case follows from the same deterministic inequalities.

\noindent Although the cited result is stated in finite dimensions, its proof applies in the present separable Hilbert setting: the deterministic part uses the constrained optimality inequality, the Bregman three-point identity, convex combinations, and Cauchy--Schwarz. Its probabilistic part uses scalar exponential estimates for $\langle\xi_k,u_k\rangle$ and $\|\xi_k\|^2$. The proof of its Lemma~2.1 establishes the former using only $|\langle\xi_k,u_k\rangle|\leq\|\xi_k\|\|u_k\|$ and scalar moment inequalities, which remain valid in a Hilbert space. All sums of iterates in that argument are finite, so no dimensional approximation or interchange of infinite series of iterates is required.
\end{proof}

\begin{lemma}\label{lem:log_k_implication}
\noindent For real numbers $K\geq8$, $b>0$, and $\alpha\in(1/2,1)$,
\[
K\geq\bigl(b\log(\max\{1,b\})\bigr)^{1/\alpha}
\quad\Longrightarrow\quad
K^{-\alpha}\log K\leq\frac4b.
\]
\end{lemma}
\begin{proof}
\noindent The function $K\mapsto K^{-\alpha}\log K$ is decreasing on $[8,\infty)$. If $b\leq5$,
\[
K^{-\alpha}\log K\leq\frac{\log8}{\sqrt8}<\frac45\leq\frac4b.
\]
If $b>5$, then $b\log b>8$. Under the assumed lower bound on $K$,
\[
K^{-\alpha}\log K
\leq\frac{\log(b\log b)}{\alpha b\log b}
\leq\frac{2\log(b^2)}{b\log b}=\frac4b.
\]
\end{proof}

\begin{proof}{\Cref{cor:smd_last_iterate_rep_learner}}
\noindent Write $Q_\delta=M^2+\sigma^2(1+2\log(4/\delta))$, as in the statement. It suffices to choose an integer $K$ satisfying
\begin{align}
K&\geq\max\{8,(2L)^{1/\alpha}\},\label{eq:smd_unbiased_k_bound_smooth}\\
K&\geq\max\left\{
\frac{42M^2+613\sigma^2\log(16/\delta)}{\tau/2},
\frac{8LM}{\sqrt{\tau/2}}
\right\}^{\frac1{2\alpha-1}},\label{eq:smd_unbiased_k_bound_div}\\
K&\geq\max\left\{
\frac{12LR^2}{\varepsilon},
\left(\frac{12R^2}{\varepsilon}\right)^{\frac1{1-\alpha}}
\right\},\label{eq:smd_unbiased_k_bound_opt_err}\\
K&\geq\bigl(b\log b\bigr)^{1/\alpha},\qquad
b=1+\frac{96Q_\delta}{\varepsilon}.\label{eq:smd_unbiased_k_bound_log}
\end{align}
The first condition ensures the step-size restriction for both theorems.

\paragraph{Reproducibility.}
\noindent Apply \Cref{thm:hp_reproducibility_corrected} with failure probability $\delta/2$. Rounding its constants upwards gives
\begin{align*}
\overline D_\psi(x_{K+1},x'_{K+1})
&\leq K^{1-2\alpha}\bigl(42M^2+613\sigma^2\log(16/\delta)\bigr)
+56L^2M^2K^{2-4\alpha}\\
&\leq\tau/2+\tau/2=\tau,
\end{align*}
where the second line follows from \eqref{eq:smd_unbiased_k_bound_div}.

\paragraph{Optimization error.}
\noindent Apply \Cref{thm:smd_last_iterate_optimization_error} with failure probability $\delta/2$. Since $D_\psi(x_\star,x_1)\leq R^2$,
\[
\Delta(x_{K+1})
\leq4LR^2K^{-1}+4R^2K^{\alpha-1}+4Q_\delta K^{-\alpha}\log(eK).
\]
The first two terms are at most $\varepsilon/3$ each by \eqref{eq:smd_unbiased_k_bound_opt_err}. For $K\geq8$, $\log(eK)\leq2\log K$. By \Cref{lem:log_k_implication} and \eqref{eq:smd_unbiased_k_bound_log}, the third term is at most
\[
\frac{32Q_\delta}{b}
=\frac{32Q_\delta}{1+96Q_\delta/\varepsilon}
\leq\frac\varepsilon3.
\]
This also covers $Q_\delta=0$. Thus the optimization error is at most $\varepsilon$ on this event.

\noindent A union bound gives both conclusions with probability at least $1-\delta$. Taking the ceiling of the smallest real number satisfying the four sufficient conditions gives the stated query-complexity upper bound. In particular,
\[
\left[\left(1+\frac{96Q_\delta}{\varepsilon}\right)
\log\left(1+\frac{96Q_\delta}{\varepsilon}\right)\right]^{1/\alpha}
=O\left(1+\left[\frac{Q_\delta}{\varepsilon}
\log\left(e+\frac{Q_\delta}{\varepsilon}\right)\right]^{1/\alpha}\right),
\]
with the constant depending only on $\alpha$. Uniformity follows from the common bounds defining the class.
\end{proof}

\begin{proof}{\Cref{cor:SsGM_last_iterate_rep_learner}}
\noindent Take $\psi=\frac12\|\cdot\|^2$ on $U=\cH$. Both compatibility assumptions hold on every nonempty closed convex $\cK$, the SMD update is \eqref{eq:SsGM_update}, and $\overline D_\psi(x,y)=\|x-y\|^2$. Moreover, $\|x_\star-x_1\|\leq R$ implies
\[
D_\psi(x_\star,x_1)=\frac12\|x_\star-x_1\|^2\leq R^2/2\leq R^2.
\]
Thus the preceding proof applies without changing any constant or sufficient lower bound on $K$, and yields the claimed query complexity.
\end{proof}

\end{document}